%% file: main.tex
\documentclass[10pt,twocolumn,letterpaper]{article}

\usepackage[pagenumbers]{cvpr}

\input{preamble}
\usepackage{longtable}
\usepackage{booktabs}
\usepackage{array}
\usepackage{amssymb}
\usepackage{dsfont}
\usepackage[table]{colortbl}

\definecolor{cvprblue}{rgb}{0.21,0.49,0.74}
\usepackage[pagebackref,breaklinks,colorlinks,allcolors=cvprblue]{hyperref}
\usepackage{placeins}

\def\confName{CVPR}
\def\confYear{2027}

\title{PhysMap: Online Gaussian Splatting Mapping of Physical Parameters for Interactive Scenes}

\author{Sibaek Lee \quad Seongbo Ha \quad Minchul Kang \quad Kyeongsu Kang \quad Hyeonwoo Yu\\
Department of Intelligent Robotics, Sungkyunkwan University\\
{\tt\small \{lmjlss, sobo3607, kmc6042, thithin0821, hwyu\}@skku.edu}
}

\begin{document}

\twocolumn[{%
  \renewcommand\twocolumn[1][]{#1}%
  \maketitle
  \begin{center}
    \centering
    \includegraphics[width=\linewidth]{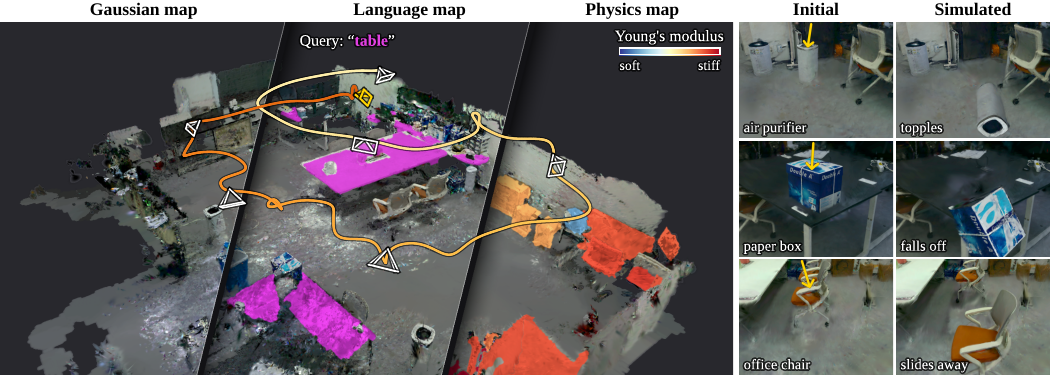}
    \captionof{figure}{PhysMap builds one Gaussian map of a real room online from a handheld RGB-D capture and attaches language features and physical parameters to every object. A text query retrieves objects in the map, and the estimated parameters drive their simulation.}
    \label{fig:teaser}
    \vspace{1em}
  \end{center}
}]

\begin{abstract}
Online 3D maps capture the geometry of a scene and answer language queries about its objects, but they do not tell how the objects respond when pushed or pressed. Existing estimators of physical parameters work offline on one finished object at a time and from appearance alone. We present PhysMap, an online Gaussian splatting SLAM system that estimates the density, Young's modulus, and Poisson's ratio of every object from the DINOv3 features that also answer open-vocabulary queries. Each appearance estimate carries a standard deviation and is fused with a prior for the recognized object category, which keeps it reliable under blur and partial views. A value measured by interaction is treated as an observation of the map like a camera frame and propagated to similar objects by a Gaussian process that also selects the next object to measure. On Replica and ScanNet, our system reduces the density error of appearance-based methods by more than half and the stiffness error by at least 20\% in under 2\,s per scene against 26\,s to 70\,min for the others, while keeping the tracking accuracy of the underlying SLAM at up to 15 FPS. It also gives the lowest mass error on ABO-500 and on real captures of weighed objects, and its parameters drive the simulation of a mapped real room. Measuring three objects per scene chosen by the Gaussian process lowers the density and stiffness errors of the others by over 25\%. Code is available at {\def\UrlBigBreaks{}\url{https://github.com/Lab-of-AI-and-Robotics/PhysMap}}.
\end{abstract}

\section{Introduction}
\label{sec:intro}
Online maps built from a moving camera have grown from recording where things are to describing what they are. Classical \cite{campos2021orb}, neural implicit \cite{mildenhall2021nerf, sucar2021imap, zhu2022nice}, and Gaussian splatting SLAM \cite{kerbl20233d, matsuki2024gaussian, keetha2024splatam} recovered the geometry and appearance of a scene, some of them in real time \cite{ha2024rgbd, lee2025lego}. Semantic SLAM then attached class labels to the reconstruction so that objects from a predefined set could be located in the map \cite{zhu2024sni, zhu2025semgauss}. Open-vocabulary SLAM replaced the fixed label set with language features so that the map could be queried in free-form words \cite{katragadda2025online, lee2025lego, ha2026langgs}. These maps tell an agent where each object is and what it is, but not how it will respond when touched. How far an object deforms when pressed, or how much force it takes to lift or push it, depends on physical parameters such as stiffness and density, which none of these maps represent. A map for interaction has to hold these parameters for every object while it is being built \cite{bohg2017interactive, gao2024physically}.

Estimating the physical parameters that govern how objects deform and move has so far been an offline step performed object by object. Some methods fit a simulator to recorded interactions with an object \cite{li2023pac, jiang2025phystwin}, which a static scene does not provide. Appearance-based methods instead predict density, Young's modulus, and Poisson's ratio. NeRF2Physics~\cite{zhai2024physical} calls a large language model for candidate materials and matches them with vision-language features of a reconstructed object, while PIXIE~\cite{le2025pixie} and VoMP~\cite{dagli2025vomp} feed visual features of the object or of its renderings into a trained network. All of them are costly and start from a finished reconstruction of a single object, while during mapping an object is first seen only in part and its reconstruction keeps changing as views arrive. They also rely on appearance alone, so their predictions degrade without warning under motion blur, sensor noise, or partial views and cannot separate materials that look alike, which the identity of the object often can. Each of them returns a single value per object, with no measure of its reliability and no way to correct it once the object is touched and measured.

We present PhysMap, an online mapping system that estimates these three parameters for every object while a Gaussian splatting SLAM system builds the map, as illustrated in Fig.~\ref{fig:teaser}. It distills DINOv3~\cite{simeoni2025dinov3} features into its Gaussians as the map is built, which lets the map answer text queries about its objects~\cite{barsellotti2025talking} as open-vocabulary maps do. From the same features it predicts the three parameters, so the estimate of each object is available during mapping and improves as more of the object is seen. Since the category of an object narrows down its material, PhysMap also recognizes it by matching the same features with object names. It then fuses the appearance estimate and a prior for that category according to their uncertainty. Clear views thus make the estimate follow the appearance cue, and degraded views shift it toward the category prior. The estimation runs alongside tracking and mapping at up to 15 FPS and calls no language model.

Visual estimates remain approximate. The networks that produce them are trained on typical values of a material rather than measured ones~\cite{dagli2025vomp, le2025pixie}, and objects of the same kind can still differ widely in their physical parameters~\cite{ashby1997cellular, ross2010wood}. An agent can measure these parameters by interacting, lifting an object to weigh it or pressing it to see how it deforms. PhysMap therefore treats a measured value as an observation of the map just as it treats a camera frame. The agent cannot touch every object, but objects in one scene that look alike, such as the chairs of one dining set or the cushions of one sofa, usually share these parameters, so a measured value can be propagated to them. The errors of all objects are modeled jointly with a Gaussian process~\cite{kennedy2001bayesian} that needs nothing beyond what the map already holds. Its covariance uses the fused standard deviation, the material, and the same features that answer text queries, so a single measurement corrects the objects that share the material or the appearance of the measured one, each by an amount that grows with its uncertainty. The same uncertainty selects the next object to measure as the one that tells the most about the others. Experiments on Replica, ScanNet, ABO-500, and real captures with weighed objects show that PhysMap gives the most accurate density on all four datasets and the most accurate modulus on Replica and ScanNet while keeping the tracking accuracy of the underlying SLAM, and that measuring three objects per scene chosen this way lowers the density and stiffness errors of the others by over 25\%. We will release the code, the material labels with reference values, and the real captures. Our main contributions are:
\begin{itemize}\itemsep2pt \parskip0pt \parsep0pt
\item We present PhysMap, the first system to our knowledge that estimates the physical parameters of every object from vision during Gaussian splatting SLAM, using the open-vocabulary features that also answer text queries.
\item We propose an uncertainty-aware fusion of an appearance estimate and a category prior, which estimates the parameters more accurately than appearance-based methods.
\item We introduce measurement propagation, which corrects the estimates of similar objects from a measured value through the uncertainties of the map and uses the same uncertainties to choose the next object to measure.
\end{itemize}

\section{Related Work}
\label{sec:related}

\subsection{Online Mapping beyond Geometry}
\label{sec:related_slam}

The content of maps built by SLAM has grown steadily. Semantic SLAM adds labels from a predefined set of classes to the reconstructed geometry \cite{zhu2024sni, zhu2025semgauss}. Feature fields distill the features of 2D foundation models into Gaussians so that a scene can be segmented or queried in language \cite{zhou2024feature, qin2024langsplat, ye2024gaussian, li2025scenesplat}, but they work offline on a finished reconstruction. Open-vocabulary SLAM distills such features online \cite{katragadda2025online, lee2025lego, ha2026langgs}. None of these maps describes how the objects respond to forces. PhysMap infers the physical parameters from the same features that answer text queries, stores them with an uncertainty, and corrects them when the agent measures an object.

\subsection{Physical Parameters of Objects and Scenes}
\label{sec:related_params}

Reconstructed objects can be set in motion by attaching a physics solver to their Gaussians \cite{xie2024physgaussian, qiu2024feature} or to meshes bound to them \cite{jiang2024vr, gao2025mani, pechko2025gs}, but the physical parameters are set by hand for each selected object. Methods that recover the parameters fit a simulator to the motion of a single object, observed in videos \cite{li2023pac, jiang2025phystwin} or generated by a video diffusion model \cite{huang2024dreamphysics, liu2024physics3d, lin2025omniphysgs}, so they need recorded motion or a long optimization per object. Appearance-based methods predict the parameters of a reconstructed object from image features of its views or renderings \cite{zhai2024physical, le2025pixie, dagli2025vomp}. PhysGS~\cite{chopra2025physgs} obtains both the parameters and their uncertainty from calls to a large vision-language model on every view, and it optimizes each scene offline. At the scale of whole scenes, real-to-sim pipelines rebuild the objects as meshes for a physics engine \cite{xia2026holoscene, xia2026simrecon, moran2025splatting}, but they treat all objects as rigid bodies and run offline after the capture. PhysMap estimates online the parameters that let both deformable and rigid objects of the map interact.

\subsection{Interactive Measurement and Propagation}
\label{sec:related_measure}

Some properties of a scene are revealed only by interacting with it \cite{bohg2017interactive}. The Robot Experimenter~\cite{haughton2022real} pokes and pushes objects while it maps a scene and spreads the outcomes through the head of a neural field, but it learns from scratch without any prior, so its predictions rest on the measurements taken so far. PUGS~\cite{shuai2025pugs} spreads values queried from a vision-language model to other regions by feature similarity, again without a prior. Choosing what to measure relates to active learning \cite{sener2017active} and to sensor placement with Gaussian processes, where greedy selection by mutual information is near-optimal \cite{krause2008near}. PhysMap propagates measurements onto the estimates and uncertainties that the map already holds, and chooses the next object to measure from these uncertainties rather than from feature coverage or a covariance fixed in advance.

\section{Method}
\label{sec:method}

\begin{figure*}[t]
  \centering
  \includegraphics[width=\linewidth]{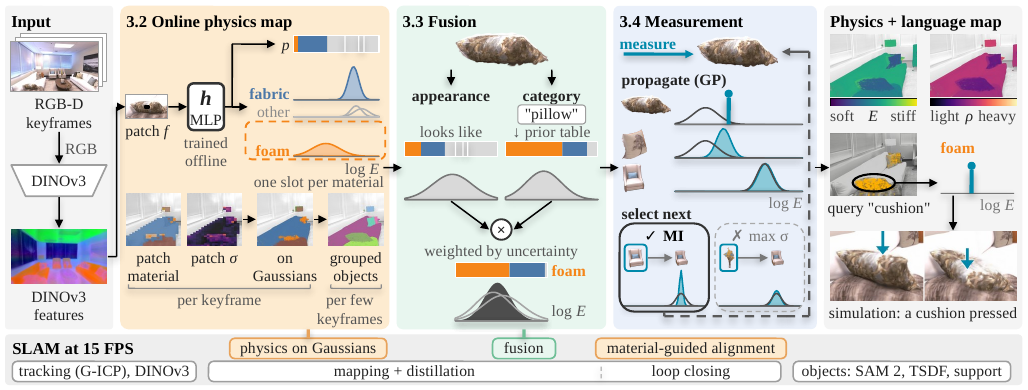}
  \caption{Overview of PhysMap on one Replica cushion. Bars are material distributions and curves are distributions of $\log E$ with standard deviation $\sigma$. A pin is a measured value, and gray and cyan curves are the estimates before and after it. The next object is chosen by mutual information rather than by the largest $\sigma$. In the bottom row, gray parts are reused from SLAM and colored parts are ours.}
  \label{fig:overview}
\end{figure*}

\subsection{System Overview}
\label{sec:method_overview}
Given a stream of RGB-D frames, the system estimates the camera poses and builds a map that stores the physical parameters of every object along with its geometry, appearance, and language features. We describe each object by its mass density $\rho$, its Young's modulus $E$ that measures stiffness, and its Poisson's ratio $\nu$ that relates lateral expansion to compression. For each object the system estimates $\boldsymbol{\theta} = [\log \rho, \log E, \nu]$ together with a vector of standard deviations $\boldsymbol{\sigma}$.

The system builds on GS-ICP SLAM~\cite{ha2024rgbd}, which represents the scene by 3D Gaussians $\mathcal{G} = \{g_i\}$~\cite{kerbl20233d} and tracks each frame with generalized ICP. Each keyframe $k$ is encoded once by DINOv3~\cite{simeoni2025dinov3} into a patch feature map $F_k$ that every part of the system shares. As in~\cite{lee2025lego}, it is distilled into a low-dimensional feature on each Gaussian with a learned decoder and is used to detect loop closures through a codebook of the features. Loops are first aligned coarsely by matching the material probabilities of the Gaussians with those of the new keyframe and then refined by generalized ICP, so the physics map also helps loop closure.

Objects are obtained in a separate process that runs in parallel with tracking and mapping. It associates class-agnostic instance masks across keyframes into objects $o \in \mathcal{O}$ and reconstructs each object as a TSDF volume~\cite{curless1996volumetric}, whose mesh is used for simulation. The distilled features and the physical predictions on the Gaussians are updated at every keyframe and the object estimates every few keyframes, so the map answers text queries and provides the parameters for interaction while mapping is still in progress. Fig.~\ref{fig:overview} illustrates the system on one cushion, with one panel for each of the following sections.

\subsection{Online Physics Map}
\label{sec:method_map}
\paragraph{Per-patch prediction.}
A small network $h$ maps each patch feature $\mathbf{f} \in F_k$ to $h(\mathbf{f}) = \big(\mathbf{p}, \{\boldsymbol{\mu}_c, \boldsymbol{\sigma}_c\}_{c \in \mathcal{C}}\big)$, namely a distribution $\mathbf{p}$ over a set $\mathcal{C}$ of 15 material classes and, for every class $c$, a mean $\boldsymbol{\mu}_c$ and a standard deviation $\boldsymbol{\sigma}_c$ of the parameters $\boldsymbol{\theta}$. The regression head has one slot per material class and is supervised only at the slot of the ground-truth class, as in Mask R-CNN~\cite{he2017mask}, so that materials that look alike but differ in stiffness are not averaged. The standard deviation is predicted per patch, so a blurred or noisy patch reports a larger uncertainty than a clear one. The network is trained offline on objects with known materials, and its deviations are calibrated on held-out objects by a single scale. Running $h$ on all patches of a keyframe takes a few milliseconds, because the DINOv3 features $F_k$ are already computed for the map.

\paragraph{Accumulation on the Gaussians.}
After each keyframe $k$, every Gaussian $g_i$ visible in it receives the prediction of the patch it falls into, where a Gaussian is visible if its depth agrees with the measured depth within $\tau_d$ and its opacity exceeds $\tau_\alpha$. Each Gaussian keeps running sums over the keyframes in which it was visible, from which it obtains a material distribution, a precision-weighted estimate, and an uncertainty for every class,
\begin{equation}
\begin{aligned}
\mathbf{p}_i &= \operatorname{softmax}\!\Big(\frac{1}{n_i\,T}\sum_{k} \log \mathbf{p}_k\Big), \\
\boldsymbol{\mu}_{i,c} &= \frac{\sum_{k} \boldsymbol{\sigma}_{k,c}^{-2} \odot \boldsymbol{\mu}_{k,c}}{\sum_{k} \boldsymbol{\sigma}_{k,c}^{-2}}, \quad
\boldsymbol{\sigma}_{i,c} = \Big(\frac{1}{n_i}\sum_{k} \boldsymbol{\sigma}_{k,c}^{2}\Big)^{1/2},
\end{aligned}
\label{eq:gaussian_estimate}
\end{equation}
where the subscript $k$ denotes this prediction in keyframe $k$, $n_i$ is the number of keyframes in which $g_i$ was visible, $T$ is a temperature fitted on held-out objects that softens the overconfident class scores of the network, and all operations are element-wise. Uncertain views thus contribute less to $\boldsymbol{\mu}_{i,c}$, while $\boldsymbol{\sigma}_{i,c}$ averages the variances instead of combining the precisions, because views of the same surface are strongly correlated and combining them would make the estimate look more certain than it is. The sums follow the map as Gaussians are added or pruned.

\paragraph{Grouping into objects.}
With the same projection, every visible Gaussian receives one vote for the object at its pixel in the instance map of the keyframe, or for the background if the pixel lies outside all objects. Each Gaussian belongs to the object or background with the most votes over all keyframes, and we write $\mathcal{G}_o$ for the Gaussians of object $o$. Voting over many views makes the assignment robust to mask errors at object boundaries. In the same pass, the patch features at the visible Gaussians of each object are averaged into an object feature $\bar{\mathbf{f}}_o$ for the category prior.

\subsection{Uncertainty-Aware Fusion}
\label{sec:method_fusion}
The appearance is unreliable in degraded views, while the category of an object constrains its material, so we combine the two and weight them by their uncertainty.

\paragraph{Category prior.}
We estimate the category of an object in the same way as a text query, by comparing its object feature $\bar{\mathbf{f}}_o$ with the text embeddings $\mathbf{t}_j$ of a vocabulary of indoor object names, which Talk2DINO~\cite{barsellotti2025talking} maps into the space of the visual features, and obtain a distribution over the names,
\begin{equation}
q_o(j) \propto \exp\!\Big(\frac{\mathbf{t}_j^\top \bar{\mathbf{f}}_o - \lambda\, \mathbf{t}_j^\top \bar{\mathbf{f}}_{\mathrm{par}(o)}}{T_q}\Big),
\label{eq:category}
\end{equation}
where all vectors have unit norm, $T_q$ is a temperature, and $\mathrm{par}(o)$ is the object that $o$ rests on. The object process finds it from the 3D extents of the reconstructed objects, as detailed in the supplementary material. Region-level vision-language features of a small object are easily mixed with those of its supporting object~\cite{jung2025details}, so a cushion on a sofa may look like a sofa. The second term lowers the score of names that also match the supporting object, and it is omitted for objects without one. A table generated with a large language model from general engineering knowledge lists for every name a material distribution and a plausible range of each parameter. Averaging these entries over the most likely names with the weights $q_o$ gives the category prior of the object, namely a material distribution $\boldsymbol{\pi}_o$ and, for each parameter, a center $\mathbf{m}_o$ and a half-width $\mathbf{r}_o$ of its range.

\paragraph{Material.}
The appearance distribution of the object is the average material distribution of its Gaussians, $\bar{\mathbf{p}}_o = \frac{1}{|\mathcal{G}_o|}\sum_{i \in \mathcal{G}_o} \mathbf{p}_i$. Combined with the material distribution $\boldsymbol{\pi}_o$ of the category prior, it gives the material of the object,
\begin{equation}
c_o = \arg\max_{c \in \mathcal{C}} \; \bar{p}_o(c)\, \pi_o(c).
\label{eq:material}
\end{equation}
The prior thus separates materials that look alike, and the appearance separates those the category allows.

\paragraph{Parameters.}
Given the material $c_o$, the appearance estimate of the parameters is the median $\hat{\boldsymbol{\mu}}_o$ of $\boldsymbol{\mu}_{i,c_o}$ over the Gaussians of the object, which is robust to boundary Gaussians with values of a neighboring object, and its uncertainty $\hat{\boldsymbol{\sigma}}_o$ is the root mean square of $\boldsymbol{\sigma}_{i,c_o}$. We treat the appearance estimate and the category prior as independent normal estimates of the same parameters, with standard deviations $\hat{\boldsymbol{\sigma}}_o$ and $\mathbf{r}_o$, and fuse them by their precisions,
\begin{equation}
\begin{aligned}
\boldsymbol{\theta}_o &= \frac{\hat{\boldsymbol{\sigma}}_o^{-2} \odot \hat{\boldsymbol{\mu}}_o + \mathbf{r}_o^{-2} \odot \mathbf{m}_o}{\hat{\boldsymbol{\sigma}}_o^{-2} + \mathbf{r}_o^{-2}}, \\
\boldsymbol{\sigma}_o &= \big(\hat{\boldsymbol{\sigma}}_o^{-2} + \mathbf{r}_o^{-2}\big)^{-1/2}.
\end{aligned}
\label{eq:fusion}
\end{equation}
The estimate thus follows the appearance in clear views and the category prior in degraded ones. Each Gaussian receives its own parameters from the same fusion, using its own material distribution and estimate with the object prior.

\subsection{Measurement Propagation and Selection}
\label{sec:method_update}
Beyond images, we treat a value measured by interacting with an object as another observation of the map, propagate it to the objects that share its material or look similar, and choose the next object to measure from the resulting uncertainty. We assume that the measured value is given.

\paragraph{Propagation.}
For each parameter, let $\theta_o$ and $\sigma_o$ be the corresponding entries of the fused estimate and its standard deviation, and let $\theta^\ast_o$ be the true value. As for the discrepancy of a computer model~\cite{kennedy2001bayesian}, we model the errors $\delta_o = \theta^\ast_o - \theta_o$ of all objects jointly as a Gaussian process with zero mean and covariance
\begin{equation}
\begin{aligned}
\kappa(o, o') &= \sigma_o\, \sigma_{o'} \big[\, w\, \mathds{1}[c_o = c_{o'}] + (1 - w)\, k_f(o, o') \big], \\
k_f(o, o') &= \exp\!\big(-\big(1 - \cos(\bar{\mathbf{f}}_o, \bar{\mathbf{f}}_{o'})\big) / \ell\big),
\end{aligned}
\label{eq:gp_kernel}
\end{equation}
where $\ell$ is a length scale and $w \in [0, 1]$ weights the two terms. Objects assigned the same material are estimated from the same class of the network $h$ and tend to share its bias, and objects that look alike tend to be misjudged in the same way. Each object keeps its own prior variance $\sigma_o^2$, and the feature term still relates objects whose material was predicted wrongly. Given the values $y_m = \theta^\ast_m + \epsilon_m$ measured for a set $\mathcal{M}$ of objects, with noise $\epsilon_m \sim \mathcal{N}(0, \sigma_n^2)$, conditioning the process on them gives the updated estimate and variance of every object $o$,
\begin{equation}
\begin{aligned}
\theta'_o &= \theta_o + \boldsymbol{\kappa}_{o\mathcal{M}} \big(\mathbf{K}_{\mathcal{M}\mathcal{M}} + \sigma_n^2 \mathbf{I}\big)^{-1} (\mathbf{y}_{\mathcal{M}} - \boldsymbol{\theta}_{\mathcal{M}}), \\
\sigma'^2_o &= \sigma_o^2 - \boldsymbol{\kappa}_{o\mathcal{M}} \big(\mathbf{K}_{\mathcal{M}\mathcal{M}} + \sigma_n^2 \mathbf{I}\big)^{-1} \boldsymbol{\kappa}_{\mathcal{M}o},
\end{aligned}
\label{eq:gp_update}
\end{equation}
where $\mathbf{K}_{\mathcal{M}\mathcal{M}}$ and $\boldsymbol{\kappa}_{o\mathcal{M}}$ collect the covariances among the measured objects and between $o$ and them. A measured object moves to its measured value up to the noise, and its error reaches the other objects in proportion to their covariance with it. Measurements are stored, and the update is recomputed from them at every online query, so objects that enter the map after an interaction are updated as well.

\begin{table*}[t]
\centering
\small
\setlength{\tabcolsep}{3pt}
\resizebox{\linewidth}{!}{%
\begin{tabular}{l ccc ccc c ccc ccc ccc ccc}
\toprule
 & \multicolumn{3}{c}{Replica, 8 scenes} & \multicolumn{3}{c}{ScanNet, 6 scenes} & Time & \multicolumn{3}{c}{ABO-500, $\times$0.6} & \multicolumn{3}{c}{ABO-500, fitted} & \multicolumn{3}{c}{Real, $\times$0.6} & \multicolumn{3}{c}{Real, fitted} \\
\cmidrule(lr){2-4} \cmidrule(lr){5-7} \cmidrule(lr){9-11} \cmidrule(lr){12-14} \cmidrule(lr){15-17} \cmidrule(lr){18-20}
Method & $\rho$ & $E$ & $\nu$ & $\rho$ & $E$ & $\nu$ & Rep.\,/\,Scan. & ADE & ALDE & MnRE & ADE & ALDE & MnRE & ADE & ALDE & MnRE & ADE & ALDE & MnRE \\
\midrule
N2P~\cite{zhai2024physical} & 0.723 & 2.781 & 0.040 & 0.633 & 2.521 & 0.041 & 48\,/\,61\,s & 424.8 & 1.958 & 0.252 & 76.4 & 1.168 & 0.438 & 3.46 & 1.092 & 0.413 & 2.35 & 0.814 & \textbf{0.507} \\
PIXIE~\cite{le2025pixie} & 0.977 & 6.928 & 0.038 & 0.804 & 10.16 & 0.031 & 26\,/\,26\,s & 178.0 & 1.505 & 0.368 & 105.8 & 1.482 & 0.379 & 2.68 & 1.006 & \textbf{0.464} & 2.35 & 1.236 & 0.360 \\
VoMP~\cite{dagli2025vomp} & 0.902 & 2.564 & \textbf{0.019} & 0.733 & 1.329 & \textbf{0.017} & 70\,/\,69\,min & 429.1 & 1.884 & 0.283 & 87.6 & 1.241 & 0.424 & 3.36 & 1.161 & 0.404 & 2.74 & 1.520 & 0.317 \\
Ours & \textbf{0.360} & \textbf{1.359} & 0.022 & \textbf{0.290} & \textbf{1.063} & \textbf{0.017} & \textbf{0.8\,/\,1.5\,s} & \textbf{71.3} & \textbf{1.248} & \textbf{0.392} & \textbf{28.0} & \textbf{0.991} & \textbf{0.481} & \textbf{2.61} & \textbf{0.910} & 0.455 & \textbf{2.23} & \textbf{0.789} & 0.495 \\
\bottomrule
\end{tabular}}
\caption{Physical parameter estimation with time per scene beyond SLAM. On ABO-500 and the real captures, the errors are those of the object mass with ADE in kg, and all methods share one volume per object scaled by 0.6 or by a factor fitted for each method on ABO-500. Lower is better except for MnRE, and bold marks the best per column. N2P denotes NeRF2Physics.}
\label{tab:main_physics}\label{tab:abo500_test}
\end{table*}
\paragraph{Selection.}
The posterior variance in Eq.~\eqref{eq:gp_update} does not depend on the measured values, so the system can choose the object to touch before the interaction. Following sensor placement with Gaussian processes~\cite{krause2008near}, we choose greedily among the objects not yet measured the one whose measurement is the most informative about the rest of the map,
\begin{equation}
m^\ast = \arg\max_{m} \sum_{d} \frac{1}{2} \log \frac{\Sigma_d(m, m) + \sigma_{n,d}^2}{\Sigma_d(m, m \mid \bar{\mathcal{M}}_m) + \sigma_{n,d}^2},
\label{eq:gp_select}
\end{equation}
where $d$ runs over the three parameters, $\boldsymbol{\Sigma}_d$ is the current posterior covariance of parameter $d$, and $\Sigma_d(m, m \mid \bar{\mathcal{M}}_m)$ is the variance of $m$ if all other unmeasured objects $\bar{\mathcal{M}}_m$ were measured as well. Each term is the gain in mutual information between the measured objects and the remaining ones when $m$ is added. It favors uncertain objects that represent many others over isolated outliers with a high variance, and the greedy choice is near-optimal because mutual information is submodular.

\section{Experiments}
\label{sec:exp}

\subsection{Experimental Setup}
\label{sec:exp_setup}

\paragraph{Datasets.}
Following NICE-SLAM~\cite{zhu2022nice}, we use eight Replica scenes~\cite{straub2019replica}, six ScanNet scenes~\cite{dai2017scannet}, and three TUM RGB-D sequences~\cite{sturm2012benchmark}, and evaluate tracking on all of them. The physical parameters are evaluated on the Replica and ScanNet scenes with their ground-truth instance maps, so that every method is evaluated on the same objects. These datasets carry no material ground truth, so we label the material of every mapped object and assign reference values by a fixed rule from public material databases~\cite{matweb,cambridge2011materials,engtoolbox}, the same sources used by VoMP~\cite{dagli2025vomp}, with Poisson's ratio of wood and foam from two material handbooks~\cite{ross2010wood,ashby1997cellular}.
This gives 181 labeled objects on Replica and 172 on ScanNet. Such references are shared by all objects of a material and can favor estimates driven by the material, so we also test against measured values on ABO-500~\cite{zhai2024physical}, 500 real products with posed views and catalog weights, and evaluate on its 100 test objects, using its validation split for hyper-parameters. To test on real scenes, we capture two desks twice each with a handheld RealSense L515 and weigh the objects on them. Each capture is mapped with SAM 2 masks, and the mapped objects are matched to the weighed objects by hand, which gives ten objects in 19 object-capture pairs. Their volumes are measured on the reconstructed meshes~\cite{downs2022google}, and details are in the supplementary material.

\paragraph{Implementation Details.}
The system runs at up to 15\,FPS on a single NVIDIA RTX 4090 GPU. DINOv3 ViT-L/16 encodes each keyframe at $768\times768$ into a $48\times48$ grid of 1024-dimensional patch features, and each Gaussian carries a 32-dimensional distilled feature. The object process obtains masks from SAM 2~\cite{ravi2025sam} and fuses each object into a TSDF volume with 2\,cm voxels. The network $h$ is a three-layer MLP trained on DINOv3 features of rendered and generated objects with known materials~\cite{dagli2025vomp,le2025pixie}, with a cross-entropy loss on the class and a $\beta$-weighted Gaussian negative log-likelihood~\cite{seitzer2022pitfalls} on the parameters, and the temperature $T$ of its accumulated class scores is 1.5. During mapping, the object-level estimate is recomputed every 10 keyframes. The category prior uses a vocabulary of 82 common indoor object names, 47 of which are annotation classes of the evaluation datasets, with the five most likely names, $T_q = 0.01$, and $\lambda = 0.7$. The prior table is generated by a language model without any access to the reference values from the material databases and is kept fixed. The prior takes the half-width of each range as its standard deviation without tuning, and every scale of it from 0.5 to 4 keeps our density and modulus errors below those of all other methods. For propagation and selection, the Gaussian process uses a measurement noise of 0.05\,dex for $\log\rho$ and $\log E$ and 0.01 for $\nu$. Its weight $w$ is 0.5 and its length scale $\ell$ is half the median of $1 - \cos$ over all pairs of object features on every dataset, without tuning.

\paragraph{Metrics.}
For density and Young's modulus we report the absolute log difference error ALDE, the mean of $|\ln \hat{y} - \ln y|$ over objects, and for Poisson's ratio the mean absolute error. On ABO-500 and the real captures we report the ADE in kg, the ALDE, and the MnRE, the mean of $\min(\hat{y}/y, y/\hat{y})$, of the object mass following~\cite{zhai2024physical}. All methods use the same volume of an object, so the ALDE and MnRE of the mass equal those of the density. For measurement propagation and selection we report the same errors on the objects that are not measured. On Replica and ScanNet it is averaged over 20 random splits of each scene into candidate and evaluation objects, and on ABO-500 the training objects are the candidates and the test objects are evaluated. Tracking and mapping are evaluated by the ATE RMSE and the PSNR of rendered keyframes.

\paragraph{Baseline Methods.}
We compare our estimates with three appearance-based methods, NeRF2Physics~\cite{zhai2024physical}, PIXIE~\cite{le2025pixie}, and VoMP~\cite{dagli2025vomp}. All of them run on the same objects of our maps, and their predictions are reduced to one value per object. For NeRF2Physics we extend its density proposal to Young's modulus and caption each object with its class name. For measurement propagation and selection we compare with the classic interpolation and graph methods, PUGS, the Robot Experimenter, and the active selection rules in Tables~\ref{tab:prop_compare} and~\ref{tab:sel_compare}. For tracking and mapping we compare with the dense SLAM systems in Table~\ref{tab:tracking}.

\subsection{Physical Parameter Estimation}
\label{sec:exp_physics}

\begin{figure*}[t]
  \centering
  \includegraphics[width=\linewidth]{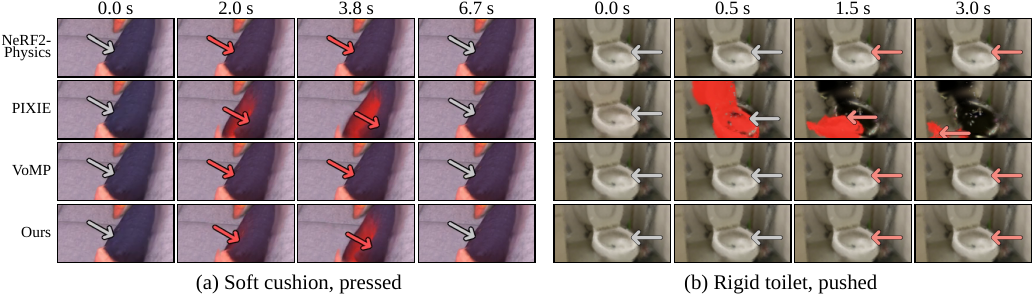}
  \caption{Simulation with the estimated parameters of each source. (a) A Replica cushion on a sofa pressed with a force rising to 80\,N. (b) A ScanNet toilet pushed from the right with a force rising to 20\,N. Red marks the deformation, and the two panels use different time steps.}
  \label{fig:sim_compare}
\end{figure*}
\begin{table*}[t]
\centering
\footnotesize
\setlength{\tabcolsep}{4pt}
\renewcommand{\arraystretch}{0.95}
\begin{tabular*}{\linewidth}{@{\extracolsep{\fill}} l cc cc cc cc cc c}
\toprule
 & \multicolumn{4}{c}{Replica} & \multicolumn{4}{c}{ScanNet} & \multicolumn{2}{c}{ABO-500} & Time (ms) \\
\cmidrule(lr){2-5} \cmidrule(lr){6-9} \cmidrule(lr){10-11}
 & \multicolumn{2}{c}{$K{=}3$} & \multicolumn{2}{c}{$K{=}10$} & \multicolumn{2}{c}{$K{=}3$} & \multicolumn{2}{c}{$K{=}10$} & $K{=}10$ & $K{=}50$ & scene / ABO \\
\cmidrule(lr){2-3} \cmidrule(lr){4-5} \cmidrule(lr){6-7} \cmidrule(lr){8-9}
Method & $\rho$ & $E$ & $\rho$ & $E$ & $\rho$ & $E$ & $\rho$ & $E$ & mass & mass & \\
\midrule
Before measurement & 0.357 & 1.348 & 0.357 & 1.348 & 0.290 & 1.052 & 0.290 & 1.052 & 1.248 & 1.248 & -- \\
\midrule
Kernel regression~\cite{watson1964smooth} & 0.389 & 1.356 & 0.298 & 1.089 & 0.370 & 1.231 & 0.301 & 1.016 & \textbf{0.971} & 0.864 & 0.02 / 0.20 \\
Nearest neighbors~\cite{cover1967nearest} & 0.427 & 1.495 & 0.362 & 1.290 & 0.381 & 1.248 & 0.340 & 1.163 & 1.152 & 0.929 & 0.03 / 0.29 \\
Harmonic propagation~\cite{zhu2003semi} & 0.336 & 1.214 & 0.280 & 1.069 & 0.297 & 0.994 & 0.289 & 0.963 & 1.093 & 0.861 & 0.16 / 10 \\
Robot Experimenter~\cite{haughton2022real} & 0.747 & 2.203 & 0.397 & 1.200 & 0.542 & 1.037 & 0.405 & 0.824 & 1.037 & \textbf{0.764} & 105 / 108 \\
PUGS~\cite{shuai2025pugs} & 0.638 & 1.947 & 0.292 & \textbf{0.843} & 0.515 & 0.973 & 0.327 & 0.673 & 1.132 & 0.807 & 0.02 / 0.22 \\
Ours & \textbf{0.305} & \textbf{1.106} & \textbf{0.251} & 0.886 & \textbf{0.258} & \textbf{0.802} & \textbf{0.225} & \textbf{0.616} & 1.099 & 0.860 & 0.03 / 0.87 \\
\bottomrule
\end{tabular*}
\caption{Propagation of $K$ measurements at the same random objects. ALDE of $\rho$ and $E$ on the unmeasured scene objects and of the mass on ABO-500, with the compared methods tuned on the other datasets. Before measurement is our fused estimate, and time is one update.}
\label{tab:prop_compare}
\end{table*}

\paragraph{Parameter values on mapped scenes.}
Table~\ref{tab:main_physics} compares the four sources on the labeled objects of Replica and ScanNet. Our map gives the lowest error for density and Young's modulus on both datasets. It reduces the density error by more than half against the best other source, and the modulus error by 47\% on Replica and 20\% on ScanNet against VoMP, while it needs less than 2\,s per scene beyond SLAM, against 26\,s to 70\,min for the others, as VoMP renders and encodes 150 views of every object. With each database alone or with SAM 2 masks instead of the ground-truth masks, our density stays the most accurate everywhere, as shown in the supplementary material. The reference $\nu$ is nearly constant across indoor materials, and VoMP, which predicts nearly every object as a stiff solid, matches it while its modulus error is large.

\paragraph{Object mass on ABO-500.}
We follow the ABO-500 protocol of NeRF2Physics~\cite{zhai2024physical}. ABO-500 provides 30 posed views of each object instead of a sequence to map, so our network $h$ and fusion run on a voxel grid of the object into which the features of these views are lifted. To compare the density alone, every source multiplies its predicted density by the same volume, carved from the NeRF depth and silhouettes, and by a factor for hollow and concave parts, either 0.6 as in NeRF2Physics or fitted for each source on the validation split. Table~\ref{tab:abo500_test} shows that our map gives the lowest error in every metric under both factors.

\paragraph{Object mass in real scenes.}
On the real captures, all sources use the mesh volume of each object and the factors of ABO-500. Table~\ref{tab:main_physics} shows that our map gives the lowest ADE and ALDE under both factors, while the highest MnRE is reached by PIXIE under the factor 0.6 and by NeRF2Physics under the fitted factors. Most of the remaining error comes from hollow objects such as the tissue boxes, the carton, and the cup, for which the map estimates the density of their material while their effective density is far lower because of the hollow interior.

\begin{table*}[t]
\centering
\footnotesize
\setlength{\tabcolsep}{4pt}
\renewcommand{\arraystretch}{0.95}
\begin{tabular*}{\linewidth}{@{\extracolsep{\fill}} l cc cc cc cc cc c}
\toprule
 & \multicolumn{4}{c}{Replica} & \multicolumn{4}{c}{ScanNet} & \multicolumn{2}{c}{ABO-500} & Time (ms) \\
\cmidrule(lr){2-5} \cmidrule(lr){6-9} \cmidrule(lr){10-11}
 & \multicolumn{2}{c}{$K{=}3$} & \multicolumn{2}{c}{$K{=}10$} & \multicolumn{2}{c}{$K{=}3$} & \multicolumn{2}{c}{$K{=}10$} & $K{=}10$ & $K{=}50$ & scene / ABO \\
\cmidrule(lr){2-3} \cmidrule(lr){4-5} \cmidrule(lr){6-7} \cmidrule(lr){8-9}
Method & $\rho$ & $E$ & $\rho$ & $E$ & $\rho$ & $E$ & $\rho$ & $E$ & mass & mass & \\
\midrule
Random & 0.305 & 1.106 & 0.251 & 0.886 & 0.258 & 0.802 & 0.225 & 0.616 & 1.099 & 0.860 & 0.00 / 0.00 \\
Uncertainty sampling & 0.355 & 1.317 & 0.264 & 0.910 & 0.243 & 0.761 & 0.233 & 0.596 & 1.194 & 0.996 & 0.27 / 78 \\
Core-set~\cite{sener2017active} & 0.292 & 1.056 & 0.246 & 0.904 & 0.268 & 0.883 & 0.241 & 0.654 & 1.173 & 0.949 & 0.25 / 56 \\
Variance reduction & 0.302 & 1.093 & 0.243 & 0.850 & 0.219 & \textbf{0.664} & 0.227 & 0.583 & \textbf{0.955} & 0.758 & 0.69 / 168 \\
Robot Experimenter~\cite{haughton2022real} & 0.311 & 1.122 & 0.246 & 0.869 & 0.271 & 0.883 & 0.232 & 0.629 & 1.132 & 0.943 & 2\,659 / 32\,846 \\
Ours & \textbf{0.259} & \textbf{0.929} & \textbf{0.234} & \textbf{0.821} & \textbf{0.212} & 0.679 & \textbf{0.220} & \textbf{0.571} & 0.974 & \textbf{0.688} & 2.1 / 1\,010 \\
\bottomrule
\end{tabular*}
\caption{Selection of the $K$ objects to measure with our propagation, metrics as in Table~\ref{tab:prop_compare}. Time for 10 objects per scene, 300 on ABO-500.}
\label{tab:sel_compare}
\end{table*}
\paragraph{Simulation with the estimated parameters.}
Fig.~\ref{fig:sim_compare} simulates a cushion and a toilet of our maps with the parameters of each source. Objects stiffer than 90\,MPa are simulated as rigid bodies, a stiffness between those of rubber and leather. The cushion yields and springs back with ours and those of PIXIE but stays rigid with those of VoMP and NeRF2Physics, and the toilet keeps its shape with ours and those of VoMP and NeRF2Physics but collapses with those of PIXIE. Each other source predicts a similar modulus for both objects and fits only one of them, while only ours fits both, with $10^{4.9}$\,Pa for the cushion and $10^{10.6}$\,Pa for the toilet. This matches their training data. The stiffness values in the training set of PIXIE lie far below measured values and those of VoMP mostly at 1\,GPa or more, as the supplementary material details. Our parameters also drive the simulation of the real room of Fig.~\ref{fig:teaser}, where pushed rigid objects topple and slide and a pressed pillow dents and recovers.

\subsection{Measurement Propagation and Selection}
\label{sec:exp_propagation}

We simulate each interaction by taking the reference value of the chosen object as its measurement, which on ABO-500 is its mass divided by 0.6 times the carved volume. Table~\ref{tab:prop_compare} compares the propagation of $K$ randomly chosen measurements, per scene on Replica and ScanNet and in total on ABO-500. On the scenes our propagation gives the lowest density error in every column and the lowest modulus error in all but one. PUGS and the Robot Experimenter interpolate the measured values without a prior, so they are far less accurate with few measurements and come close to or exceed ours with ten. On ABO-500 the objects are unrelated products rather than sets of objects in one scene, and their masses vary within a material, so the material term helps less and several other methods lower the error further.

Table~\ref{tab:sel_compare} compares the choice of the objects to measure, all with our propagation. Our selection gives the lowest error in eight of the ten columns, and with three measurements per scene it reduces the density error by 27\% on Replica and ScanNet, against 15\% and 11\% for a random choice. Choosing the most uncertain objects is mostly worse than a random choice, as these are often isolated objects. On the real captures, with only four to six weighed objects each, one measurement chosen by our selection lowers the mass error of the others from 0.911 to 0.822, and the supplementary material gives the full tables.

\subsection{Tracking and Mapping}
\label{sec:exp_slam}

\begin{table}[t]
\centering
\small
\setlength{\tabcolsep}{4pt}
\resizebox{\linewidth}{!}{%
\begin{tabular}{l ccc ccc c}
\toprule
 & \multicolumn{3}{c}{ATE RMSE (cm) $\downarrow$} & \multicolumn{3}{c}{PSNR (dB) $\uparrow$} & \\
\cmidrule(lr){2-4} \cmidrule(lr){5-7}
Method & Replica & TUM & ScanNet & Replica & TUM & ScanNet & FPS $\uparrow$ \\
\midrule
Point-SLAM~\cite{sandstrom2023point} & 0.47 & 2.51 & 10.86 & 35.6 & 21.3 & \textbf{23.3} & 0.42 \\
Loopy-SLAM~\cite{liso2024loopy} & 0.32 & 2.92 & 7.87 & 19.3 & 14.3 & 12.5 & 0.37 \\
SplaTAM~\cite{keetha2024splatam} & 0.36 & 3.26 & 12.19 & 34.2 & 23.5 & 18.8 & 0.21 \\
MonoGS~\cite{matsuki2024gaussian} & 0.31 & \textbf{1.51} & 18.13 & 35.3 & 17.8 & 16.2 & 0.68 \\
LoopSplat~\cite{zhu2025loopsplat} & 0.25 & 2.55 & \textbf{7.28} & 14.1 & 12.9 & 14.2 & 0.65 \\
LEGO-SLAM~\cite{lee2025lego} & \textbf{0.22} & 2.23 & 8.84 & \textbf{37.0} & \textbf{24.7} & 21.2 & \textbf{15.0} \\
Ours & 0.23 & 2.24 & 7.95 & 36.0 & 24.0 & 20.9 & \textbf{15.0} \\
\bottomrule
\end{tabular}}
\caption{Tracking accuracy and rendering quality. Only our map also holds physical parameters. PSNR is measured online without post-run optimization, and FPS on Replica.}
\label{tab:tracking}
\end{table}
Table~\ref{tab:tracking} compares tracking and rendering with dense SLAM systems, which except LEGO-SLAM run below 1\,FPS. Compared with LEGO-SLAM~\cite{lee2025lego}, PhysMap keeps the trajectory error within 0.01\,cm on Replica and TUM and lowers it on ScanNet, keeps the PSNR within 1\,dB while part of the mapping time goes to the physics map, and runs at the same 15\,FPS, so the physics map comes at almost no cost. The material probabilities of the map, reprojected into the new keyframe, give the loop registration a start that geometric registration alone misses after a large drift. On ScanNet, where loops close often, this coarse registration lowers the mean trajectory error from 8.72 to 7.95\,cm.

\subsection{Ablation and Further Analysis}
\label{sec:exp_ablation}

\begin{table}[t]
\centering
\small
\setlength{\tabcolsep}{4pt}
\resizebox{\linewidth}{!}{%
\begin{tabular}{l cccc cccc}
\toprule
 & \multicolumn{4}{c}{Replica} & \multicolumn{4}{c}{ScanNet} \\
\cmidrule(lr){2-5} \cmidrule(lr){6-9}
Variant & Acc$\uparrow$ & $\rho\downarrow$ & $E\downarrow$ & $\nu\downarrow$ & Acc$\uparrow$ & $\rho\downarrow$ & $E\downarrow$ & $\nu\downarrow$ \\
\midrule
MLP only & 28.7 & 0.993 & 3.084 & 0.030 & 34.3 & 0.794 & 2.164 & 0.026 \\
Prior only & 67.4 & 0.362 & 1.740 & \textbf{0.016} & \textbf{80.2} & 0.395 & 1.792 & 0.016 \\
Fusion w/o $\sigma$ & \textbf{77.9} & 0.371 & \textbf{1.246} & \textbf{0.016} & 66.9 & 0.303 & 1.241 & \textbf{0.015} \\
Ours & \textbf{77.9} & \textbf{0.360} & 1.359 & 0.022 & 66.9 & \textbf{0.290} & \textbf{1.063} & 0.017 \\
\bottomrule
\end{tabular}}
\caption{Fusion ablation on the scene objects of Table~\ref{tab:main_physics}.}
\label{tab:ablation_fusion}
\end{table}

\paragraph{Fusion ablation.}
Table~\ref{tab:ablation_fusion} compares our fusion with the network $h$ alone, the category prior alone, and an average of the two with equal weights. The network alone is no more accurate than the appearance-based methods of Table~\ref{tab:main_physics}, with a density error of 0.993 on Replica against 0.723 for NeRF2Physics, so our accuracy comes from combining it with the prior. Motion blur and low light degrade the appearance on ScanNet, so the prior alone gives the highest material accuracy there, while the fusion gives the most accurate density on both datasets and modulus on ScanNet.

\paragraph{Robustness and online estimates.}
Under blur and noise the predicted deviation grows while the prediction stays within it, so the fusion relies more on the prior when the appearance degrades, as detailed in the supplementary material.
During mapping, an object receives an estimate at the first online query that sees it, and over the 14 scenes 65\% of the labeled objects have one after a quarter of the keyframes and 92\% after half. These first estimates come from partial views, yet their density and modulus errors of 0.409 and 1.273 are already below the final errors of the appearance-based methods on the same objects, and they reach 0.342 and 1.265 at the end. Measuring three objects chosen by our selection at the third online query lowers the final density and modulus errors of the others from 0.337 to 0.280 and from 1.215 to 1.022, including those mapped later.

\subsection{Limitations and Future Work}
\label{sec:exp_limitations}
The network predicts the density of the material as if each object were solid, while a hollow object such as a box or a cup has a lower effective density, and the content of a container such as the water in a bottle changes its mass without being visible. Propagation can also wrongly carry the correction to look-alike objects that differ inside or in structure, such as an empty and a filled box in our real captures. On the scenes the measurements are reference values, and Young's modulus and Poisson's ratio are compared only with reference values, since measuring them requires tests on cut samples of each material. Obtaining the measurements from contact during mapping and estimating friction, which depends on the contact pair, are left to future work.

\section{Conclusion}
\label{sec:conclusion}
We presented PhysMap, which estimates the density, Young's modulus, and Poisson's ratio of every object during Gaussian splatting SLAM by fusing an appearance estimate with a category prior according to their uncertainty and by propagating measured values with a Gaussian process. It is more accurate than appearance-based methods at a fraction of their cost, so the map can be simulated while it is being built. Measuring three objects per scene chosen by the same process lowers the errors of the others by over 25\%.

{
    \small
    \bibliographystyle{ieeenat_fullname}
    \bibliography{main}
}

\input{sec/X_suppl}

\end{document}

%% file: sec/X_suppl.tex
\clearpage
\setcounter{page}{1}
\maketitlesupplementary

This supplementary material gives the details that the main paper leaves out. Sec.~\ref{sec:supp_impl} gives further details of the method, Sec.~\ref{sec:supp_data} describes the data and the evaluation protocols together with our real-world captures, and Sec.~\ref{sec:supp_results} reports further results and the full tables.

\setcounter{section}{0}\renewcommand{\thesection}{\Alph{section}}
\setcounter{table}{0}\renewcommand{\thetable}{S\arabic{table}}
\setcounter{figure}{0}\renewcommand{\thefigure}{S\arabic{figure}}
\setcounter{equation}{0}\renewcommand{\theequation}{S\arabic{equation}}
\makeatletter\@ifpackageloaded{hyperref}{%
  \renewcommand{\theHsection}{supp.\Alph{section}}\renewcommand{\theHtable}{supp.\arabic{table}}%
  \renewcommand{\theHfigure}{supp.\arabic{figure}}\renewcommand{\theHequation}{supp.\arabic{equation}}}{}\makeatother

\section{Method Details}
\label{sec:supp_impl}

\subsection{Network $h$ and Training Data}
\label{sec:supp_net}

The network $h$ predicts 15 material classes and their parameters from DINOv3 ViT-L/16 patch features and is trained on three sources. The first is the GVM set of VoMP~\cite{dagli2025vomp}, 1,553 objects made of 3,555 parts, each labeled with a material and its values. We render each object from 48 views, or from 144 views if its main material is rare. The second is PIXIEVERSE~\cite{le2025pixie}, from which we use the 751 objects of four indoor categories rendered from 200 views each to add the rubber and thin metal objects that are rare in the first source. For both, the features are lifted to object voxels and averaged over the views, and a training sample is the averaged feature of one voxel. The third is a set of object images generated with FLUX.1-dev and segmented with SAM~\cite{kirillov2023segment} to cover materials that are rare in 3D asset collections. Its samples are the features of single patches, and it is used for training only. GVM keeps its official split and PIXIEVERSE is split 90/5/5 by object, so that validation and test objects share no group with the training objects.

The values of the two 3D sources lean in opposite directions. The moduli of PIXIEVERSE are presets of its simulator and lie up to 700 times below measured values. GVM gives at least 1\,GPa to 90\% of the 3,555 parts we use. Even its fabric and leather parts, such as the covers of sofas and armchairs, are labeled at about 0.1\,GPa, 60 to 70 times the foam reference in Table~\ref{tab:supp_ref_values}. This is consistent with the soft predictions of PIXIE and the stiff predictions of VoMP in Fig.~\ref{fig:sim_compare} of the main paper. We therefore keep only the material labels of PIXIEVERSE and sample its values, like those of the generated images, from the material ranges of the Engineering ToolBox~\cite{engtoolbox}. Training batches are balanced over classes, then over objects, then over samples, so that the many stiff parts of GVM do not outweigh the soft classes. With this balance the predicted class distribution approximates the class likelihood up to a constant, so its product with the category prior in Eq.~\eqref{eq:material} of the main paper acts as a posterior.

The network normalizes its input with a layer normalization and passes it through a three-layer trunk of 512 units with layer normalization, GELU, and a dropout of 0.1. One head gives the 15 class logits, and the other gives for every class a mean and a log-variance of $(\log\rho, \log E, \nu)$, with $\nu$ bounded to $(0, 0.5)$ by a scaled sigmoid. For a sample of ground-truth class $c^\ast$ with standardized targets $z_d$, $d = 1, 2, 3$, let $\hat{\mu}_d$ and $s_d$ be the predicted mean and standard deviation at the slot of $c^\ast$ in the same units. The loss is the cross-entropy plus the $\beta$-weighted Gaussian negative log-likelihood~\cite{seitzer2022pitfalls}
\begin{equation}
\mathcal{L} = -\log p(c^\ast) + \frac{1}{3}\sum_{d=1}^{3} \operatorname{sg}\!\big(s_d^{2\beta}\big)\Big(\frac{(\hat{\mu}_d - z_d)^2}{2 s_d^2} + \frac{1}{2}\log s_d^2\Big),
\label{eq:supp_loss}
\end{equation}
where $p$ is the predicted class distribution, $\operatorname{sg}$ stops the gradient, and $\beta = 0.5$. The log-variance is clipped to $[-6, 4]$ so that $s_d$ stays between 0.05 and 7.4 and cannot collapse to zero. After training, the deviation used by the map is
\begin{equation}
\boldsymbol{\sigma} = \tau\,\mathbf{s}, \qquad \tau = \frac{1}{2}\,Q_{0.95}\Big(\frac{|\hat{\mu}_{\log E} - y_{\log E}|}{s_{\log E}}\Big),
\label{eq:supp_calib}
\end{equation}
where $\mathbf{s}$ is the predicted deviation and $y$ the target in the original units, and $Q_{0.95}$ is the 95\% quantile over the held-out objects. The resulting $\tau = 2.60$ scales all three parameters, and two scaled deviations cover 95\% of the held-out errors of $\log E$. The class temperature $T = 1.5$ minimizes the negative log-likelihood of the classes on the validation objects.

The network is trained with AdamW at a learning rate of $3\times10^{-4}$ with cosine decay and a weight decay of $10^{-4}$ for 40 epochs of 200 batches of 4,096 samples, with a label smoothing of 0.05. We keep the epoch with the lowest sum of the class-averaged error rate and the mean absolute errors of $\log\rho$, $\log E$, and $\nu / 0.05$ on the validation objects. Since the features within one part or object are nearly identical, at most 200 samples are drawn from each. The training split holds 455,317 GVM, 139,800 PIXIEVERSE, and 90,000 generated samples.

\subsection{Physics Map on the Gaussians}
\label{sec:supp_physmap}

We set $\tau_d = 6$\,cm and $\tau_\alpha = 0.1$ for the visibility test of Sec.~\ref{sec:method_map} of the main paper. For the object votes, each Gaussian keeps eight slots instead of a count for every object, and each slot holds one object and its number of votes. A vote for an object without a slot takes over the slot with the fewest votes and adds one to its count. In a synthetic test with 25\% of the votes spread at random over 40 objects, this gives the same assignment as counting every object. Only objects with at least 20 assigned Gaussians receive an estimate. The object estimates are recomputed every 10 keyframes during mapping and once more at the end of the sequence, and the accumulation takes 2 to 8\,ms per keyframe.

Each Gaussian also receives its own values from the fusion with the prior of its object. For a Gaussian $g_i$ of object $o$ with the accumulated distribution $\mathbf{p}_i$, means $\boldsymbol{\mu}_{i,c}$, and deviations $\boldsymbol{\sigma}_{i,c}$ of Eq.~\eqref{eq:gaussian_estimate} of the main paper,
\begin{equation}
\begin{aligned}
c_i &= \arg\max_{c \in \mathcal{C}} \; p_i(c)\, \pi_o(c), \\
\boldsymbol{\theta}_i &= \frac{\boldsymbol{\sigma}_{i,c_i}^{-2} \odot \boldsymbol{\mu}_{i,c_i} + \mathbf{r}_o^{-2} \odot \mathbf{m}_o}{\boldsymbol{\sigma}_{i,c_i}^{-2} + \mathbf{r}_o^{-2}},
\end{aligned}
\label{eq:supp_gauss_fusion}
\end{equation}
with the category prior $\boldsymbol{\pi}_o$, $\mathbf{m}_o$, and $\mathbf{r}_o$ of the object. Gaussians of the background and of objects with fewer than 20 Gaussians use $c_i = \arg\max_c p_i(c)$ and $\boldsymbol{\theta}_i = \boldsymbol{\mu}_{i,c_i}$ without a prior. These per-Gaussian values give the cell densities of the ABO-500 protocol in Sec.~\ref{sec:supp_abo}.

\subsection{Category Prior}
\label{sec:supp_prior_table}

The vocabulary contains 82 common object names, 47 of which are annotation classes of Replica or ScanNet. Names that match an annotation class exactly cover 76\% of the labeled objects on Replica and 77\% on ScanNet. The prior table is generated with a large language model from general engineering knowledge, without access to the reference values of Sec.~\ref{sec:supp_refsrc}, and kept fixed. It assigns each name a distribution over the 15 material classes, a range of $\log_{10} E$, and a range of $\log_{10}\rho$, and the range of $\nu$ follows from the $\nu$ ranges of its materials weighted by this distribution. On the 270 labeled objects whose ground-truth class is in the vocabulary, the most likely material of the table matches the labeled material for 70\% of the objects. The center of the table range differs from the reference value by 0.55\,dex in the median for Young's modulus, a factor of 3.5, and by 0.11\,dex for density, and 24\% and 8\% of the references lie outside the range.

The table gives a range for each parameter without a stated confidence. To fuse it in closed form with the normal estimate of the network, we treat it as a normal distribution centered on the range with the half-width as its standard deviation, and this choice is not tuned. Table~\ref{tab:supp_prior_width} scales this standard deviation by a factor $k$. For every $k$ from 0.5 to 4, the density and modulus errors stay below those of the appearance-based methods in Table~\ref{tab:main_physics} of the main paper.

\begin{table}[t]
\centering
\small
\begin{tabular}{c ccc ccc}
\toprule
 & \multicolumn{3}{c}{Replica} & \multicolumn{3}{c}{ScanNet} \\
\cmidrule(lr){2-4} \cmidrule(lr){5-7}
$k$ & $\rho$ & $E$ & $\nu$ & $\rho$ & $E$ & $\nu$ \\
\midrule
0.5 & 0.350 & 1.377 & 0.021 & 0.322 & 1.201 & 0.016 \\
1 (ours) & 0.360 & 1.359 & 0.022 & 0.290 & 1.063 & 0.017 \\
2 & 0.394 & 1.291 & 0.023 & 0.324 & 0.979 & 0.018 \\
4 & 0.426 & 1.298 & 0.024 & 0.362 & 0.978 & 0.018 \\
\bottomrule
\end{tabular}
\caption{Sensitivity to the width of the category prior, whose standard deviation is $k$ times the half-width of its range. ALDE of $\rho$ and $E$ and MAE of $\nu$ on the objects of Table~\ref{tab:main_physics} of the main paper.}
\label{tab:supp_prior_width}
\end{table}

Table~\ref{tab:supp_prior_full} lists the 82 names with their entries. Every class receives an additional weight of 0.01 before the material distribution of a name is normalized, so that no material is excluded.

\begin{table*}[t]
\centering
\scriptsize
\setlength{\tabcolsep}{3pt}
\begin{tabular}[t]{l l c c}
\toprule
Name & Materials & $\log_{10} E$ & $\log_{10}\rho$ \\
\midrule
sofa & Fa\,.70 Le\,.30 & 5.5--7.7 & 2.1--2.6 \\
armchair & Fa\,.60 Le\,.30 Wd\,.10 & 5.5--7.7 & 2.1--2.6 \\
chair & Wd\,.40 Fa\,.25 Pl\,.20 Le\,.10 Al\,.05 & 6.0--10.5 & 2.3--3.0 \\
stool & Wd\,.50 Fa\,.25 Pl\,.15 Al\,.10 & 6.0--10.5 & 2.3--3.0 \\
bench & Wd\,.70 Fa\,.20 Al\,.10 & 8.0--10.5 & 2.5--3.0 \\
ottoman & Fo\,.40 Fa\,.40 Le\,.20 & 5.0--7.0 & 2.0--2.5 \\
table & Wd\,.70 Gl\,.15 Al\,.10 Pl\,.05 & 9.0--10.8 & 2.6--3.0 \\
coffee table & Wd\,.70 Gl\,.20 Al\,.10 & 9.0--10.8 & 2.6--3.0 \\
side table & Wd\,.70 Gl\,.15 Al\,.15 & 9.0--10.8 & 2.6--3.0 \\
desk & Wd\,.80 Al\,.10 Pl\,.10 & 9.0--10.5 & 2.6--3.0 \\
nightstand & Wd\,.90 Pl\,.10 & 9.0--10.5 & 2.6--3.0 \\
cabinet & Wd\,.80 Al\,.10 Pl\,.10 & 9.0--10.5 & 2.6--3.0 \\
shelf & Wd\,.70 Al\,.20 Pl\,.10 & 9.0--10.8 & 2.6--3.0 \\
bookshelf & Wd\,.90 Al\,.10 & 9.0--10.5 & 2.6--3.0 \\
cushion & Fo\,.70 Fa\,.25 Le\,.05 & 4.0--5.7 & 1.6--2.1 \\
pillow & Fo\,.70 Fa\,.30 & 4.0--5.7 & 1.6--2.1 \\
blanket & Fa\,.95 & 4.5--6.0 & 1.9--2.5 \\
mattress & Fo\,.80 Fa\,.20 & 4.0--5.7 & 1.6--2.1 \\
bed & Fa\,.70 Wd\,.30 & 4.5--6.5 & 1.9--2.5 \\
curtain & Fa\,.95 & 5.0--6.5 & 2.0--2.5 \\
rug & Fa\,.95 & 5.5--7.0 & 2.3--2.6 \\
towel & Fa\,.95 & 4.5--6.0 & 2.0--2.5 \\
clothes & Fa\,.90 Le\,.10 & 4.5--6.0 & 2.0--2.5 \\
bag & Fa\,.50 Le\,.30 Pl\,.20 & 6.0--8.0 & 2.3--2.8 \\
backpack & Fa\,.70 Pl\,.20 Le\,.10 & 6.0--8.0 & 2.3--2.8 \\
shoes & Le\,.50 Fa\,.30 Ru\,.20 & 6.0--8.0 & 2.5--3.0 \\
lamp & Fa\,.35 Al\,.25 Gl\,.20 Pl\,.20 & 8.0--10.5 & 2.4--3.0 \\
ceiling light & Gl\,.40 Al\,.30 Pl\,.30 & 9.0--11.0 & 2.8--3.4 \\
blinds & Pl\,.50 Al\,.30 Fa\,.20 & 8.5--10.5 & 2.6--3.0 \\
window & Gl\,.80 Wd\,.10 Al\,.10 & 10.0--11.0 & 3.3--3.5 \\
door & Wd\,.80 Al\,.10 Gl\,.10 & 9.0--10.5 & 2.6--3.0 \\
mirror & Gl\,.90 & 10.0--11.0 & 3.3--3.5 \\
picture frame & Wd\,.40 Pa\,.30 Gl\,.20 Al\,.10 & 8.5--10.5 & 2.5--3.0 \\
whiteboard & Pl\,.50 Al\,.30 Gl\,.20 & 9.0--10.5 & 2.6--3.0 \\
television & Pl\,.60 Gl\,.30 Al\,.10 & 9.5--11.0 & 2.8--3.2 \\
monitor & Pl\,.70 Gl\,.30 & 9.5--11.0 & 2.8--3.2 \\
keyboard & Pl\,.90 & 9.0--9.7 & 2.9--3.1 \\
book & Pa\,.90 Le\,.10 & 8.0--9.7 & 2.7--3.0 \\
box & Pa\,.70 Pl\,.20 Wd\,.10 & 8.0--9.7 & 2.3--2.9 \\
cardboard box & Pa\,.95 & 8.0--9.5 & 2.3--2.8 \\
tissue box & Pa\,.80 Pl\,.20 & 8.0--9.5 & 2.3--2.8 \\
\bottomrule
\end{tabular}\hfill
\begin{tabular}[t]{l l c c}
\toprule
Name & Materials & $\log_{10} E$ & $\log_{10}\rho$ \\
\midrule
basket & Or\,.50 Pl\,.30 Al\,.20 & 8.0--9.5 & 2.5--3.0 \\
laundry basket & Pl\,.80 Or\,.20 & 8.5--9.7 & 2.8--3.0 \\
trash bin & Pl\,.70 Al\,.30 & 8.5--10.5 & 2.9--3.4 \\
bottle & Pl\,.50 Gl\,.50 & 9.0--11.0 & 2.9--3.4 \\
vase & Ce\,.60 Gl\,.30 Sn\,.10 & 9.5--11.0 & 3.3--3.5 \\
potted plant & Or\,.80 Ce\,.20 & 6.5--8.0 & 2.5--3.0 \\
plant stand & Wd\,.50 Al\,.50 & 9.0--11.0 & 2.6--3.4 \\
pot & Ce\,.60 Pl\,.20 Al\,.20 & 9.0--11.0 & 3.0--3.4 \\
plate & Ce\,.80 Gl\,.10 Pl\,.10 & 9.5--11.0 & 3.3--3.5 \\
bowl & Ce\,.70 Gl\,.20 Pl\,.10 & 9.5--11.0 & 3.3--3.5 \\
cup & Ce\,.70 Gl\,.20 Pl\,.10 & 9.5--11.0 & 3.3--3.5 \\
candle & Or\,.90 & 6.0--7.0 & 2.9--3.0 \\
clock & Pl\,.60 Al\,.20 Wd\,.20 & 9.0--11.0 & 2.9--3.4 \\
scale & Pl\,.60 Gl\,.20 Al\,.20 & 9.0--11.0 & 2.9--3.4 \\
refrigerator & St\,.80 Pl\,.20 & 10.0--11.5 & 3.3--3.9 \\
microwave & St\,.70 Pl\,.30 & 10.0--11.5 & 3.3--3.9 \\
toaster & St\,.70 Pl\,.30 & 10.0--11.5 & 3.3--3.9 \\
toaster oven & St\,.80 Gl\,.20 & 10.0--11.5 & 3.3--3.9 \\
sink & Ce\,.60 St\,.40 & 10.0--11.5 & 3.3--3.9 \\
toilet & Ce\,.95 & 10.0--11.0 & 3.3--3.5 \\
bathtub & Ce\,.60 Pl\,.40 & 10.0--11.0 & 3.0--3.5 \\
dish rack & St\,.60 Pl\,.40 & 9.5--11.5 & 2.9--3.9 \\
guitar & Wd\,.90 & 9.0--10.5 & 2.6--2.9 \\
guitar case & Pl\,.50 Fa\,.50 & 8.0--9.5 & 2.5--3.0 \\
bicycle & Al\,.60 St\,.40 & 10.5--11.5 & 3.4--3.9 \\
ball & Ru\,.70 Le\,.30 & 6.0--7.5 & 2.0--3.0 \\
toy & Pl\,.50 Ru\,.30 Fa\,.20 & 6.0--9.5 & 2.0--3.0 \\
crate & Al\,.50 Pl\,.30 Wd\,.20 & 9.0--11.0 & 2.6--3.5 \\
pallet & Wd\,.80 Pl\,.20 & 9.5--10.5 & 2.6--3.0 \\
container & St\,.50 Pl\,.50 & 9.0--11.5 & 2.9--3.9 \\
drum & St\,.60 Pl\,.40 & 9.0--11.5 & 2.9--3.9 \\
bucket & Pl\,.80 Al\,.20 & 9.0--10.8 & 2.9--3.4 \\
traffic cone & Ru\,.60 Pl\,.40 & 7.0--9.5 & 2.9--3.1 \\
ladder & Al\,.70 Wd\,.30 & 10.0--11.0 & 2.6--3.4 \\
railing & St\,.60 Al\,.30 Wd\,.10 & 10.0--11.5 & 2.6--3.9 \\
statue & Sn\,.50 Br\,.30 Ce\,.20 & 10.0--11.3 & 3.2--3.9 \\
fruit & Or\,.95 & 6.0--7.5 & 2.9--3.1 \\
spatula & Pl\,.50 St\,.30 Wd\,.20 & 9.0--11.5 & 2.9--3.9 \\
spoon & St\,.70 Pl\,.30 & 9.0--11.5 & 2.9--3.9 \\
fork & St\,.80 Pl\,.20 & 9.0--11.5 & 2.9--3.9 \\
cutting board & Wd\,.70 Pl\,.30 & 9.0--10.5 & 2.6--3.0 \\
\bottomrule
\end{tabular}
\caption{Category prior table. Each name lists its material distribution and the ranges of $\log_{10} E$ with $E$ in Pa and of $\log_{10}\rho$ with $\rho$ in kg/m$^3$. Al aluminum, St steel, Br bronze and brass, Pl plastic, Wd wood, Pa cardboard and paper, Gl glass, Fa fabric, Le leather, Ru rubber, Ce ceramic, Sn stone, Co concrete, Or organic, Fo foam.}
\label{tab:supp_prior_full}
\end{table*}

The text embedding $\mathbf{t}_j$ of a name in Eq.~\eqref{eq:category} of the main paper is the normalized average over five prompt templates, each encoded by the CLIP ViT-B/16 text encoder and mapped into the space of the DINOv3 ViT-L/16 patch features by the released projection of Talk2DINO~\cite{barsellotti2025talking}. The object feature $\bar{\mathbf{f}}_o$ is the normalized mean of the normalized patch features at the visible Gaussians that fall into the mask of the object.

The prior of an object mixes the table entries of its five most likely names $J_o$ with the renormalized weights $w_j = q_o(j) / \sum_{j' \in J_o} q_o(j')$ of Eq.~\eqref{eq:category} of the main paper. With the material distribution $\boldsymbol{\pi}_j$ of name $j$ and its range $[l_{j,d}, u_{j,d}]$ of parameter $d$,
\begin{equation}
\begin{aligned}
\boldsymbol{\pi}_o &= \textstyle\sum_{j \in J_o} w_j\, \boldsymbol{\pi}_j, \\
m_{o,d} &= \textstyle\sum_{j \in J_o} w_j \tfrac{1}{2}(l_{j,d} + u_{j,d}), \\
r_{o,d} &= \max\big(\textstyle\sum_{j \in J_o} w_j \tfrac{1}{2}(u_{j,d} - l_{j,d}),\; r^{\min}_d\big),
\end{aligned}
\label{eq:supp_prior_mix}
\end{equation}
where the minimum half-widths $r^{\min}_d$ are 0.15 for $\log\rho$, 0.3 for $\log E$, and 0.03 for $\nu$.

\subsection{Support Relation}
\label{sec:supp_support}

The object process keeps the 3D extent of each object in a gravity-aligned frame, the range of its points between the 2nd and 98th percentiles along each axis. Another object qualifies as a supporting candidate when the bottom of the object lies above the bottom of the candidate by at least $\min(\max(5\,\mathrm{cm}, 0.25h), 0.5h)$ for a candidate of height $h$ and at most 15\,cm above its top, and when at least half of the footprint of the object lies inside the footprint of the candidate enlarged by 5\,cm. This excludes neighbors on the same floor and chairs pushed under a table. Thin objects on walls, whose thinnest axis is horizontal and below 6\,cm, take no part. With ground-truth instance maps, objects of wall-mounted classes such as pictures, windows, and doors are also excluded by their class.

After each keyframe, the object process selects at most one supporting candidate for every observed object. The supporting object is set once the same candidate is selected in 3 of the last 5 keyframes that observe the object and is removed once 3 of the last 5 find no candidate.

Table~\ref{tab:supp_parent} removes the support term of Eq.~\eqref{eq:category} of the main paper by setting $\lambda = 0$. The row with $\lambda = 0$ is computed offline from the final maps. Only the objects with a support change, and their category is recomputed from features saved in a repeated run. Without the support term the material accuracy on Replica drops from 77.9\% to 66.3\% and the density error rises from 0.360 to 0.455, as small objects on furniture take the name of their support. On ScanNet, where fewer objects rest on others, the gain is smaller.

\begin{table}[t]
\centering
\small
\setlength{\tabcolsep}{4pt}
\resizebox{\linewidth}{!}{%
\begin{tabular}{l cccc cccc}
\toprule
 & \multicolumn{4}{c}{Replica} & \multicolumn{4}{c}{ScanNet} \\
\cmidrule(lr){2-5} \cmidrule(lr){6-9}
 & Acc & $\rho$ & $E$ & $\nu$ & Acc & $\rho$ & $E$ & $\nu$ \\
\midrule
$\lambda = 0$ & 66.3 & 0.455 & 1.423 & 0.019 & 65.1 & 0.311 & 1.110 & 0.017 \\
$\lambda = 0.7$ (ours) & 77.9 & 0.360 & 1.359 & 0.022 & 66.9 & 0.290 & 1.063 & 0.017 \\
\bottomrule
\end{tabular}}
\caption{Effect of the support term of the category prior on the labeled objects of Replica and ScanNet. Material accuracy in \%, ALDE of $\rho$ and $E$, MAE of $\nu$.}
\label{tab:supp_parent}
\end{table}

\subsection{Measurement Propagation and Selection}
\label{sec:supp_gp}

The kernel of Eq.~\eqref{eq:gp_kernel} of the main paper is positive semi-definite. Its material term is a block matrix of ones over the materials, and $k_f$ is a squared exponential kernel, since $1 - \cos$ equals half the squared distance between unit-norm features. Their sum with nonnegative weights stays positive semi-definite when scaled by $\sigma_o \sigma_{o'}$. We use the same settings on every dataset without tuning. The measurement noise $\sigma_n$ is 0.05\,dex for $\log\rho$ and $\log E$ and 0.01 for $\nu$, the weight $w$ is 0.5, and the length scale $\ell$ is half the median of $1 - \cos(\bar{\mathbf{f}}_o, \bar{\mathbf{f}}_{o'})$ over all pairs of objects.

Before any measurement the covariance $\boldsymbol{\Sigma}_d$ of parameter $d$ is the matrix $\mathbf{K}_d$ of Eq.~\eqref{eq:gp_kernel} of the main paper over all objects of the map. The conditional variance in Eq.~\eqref{eq:gp_select} of the main paper is the Schur complement of $\boldsymbol{\Sigma}_d$ given the noisy measurements of the other unmeasured objects, and all candidates are scored at once from one inverse per parameter,
\begin{equation}
\Sigma_d(m, m \mid \bar{\mathcal{M}}_m) + \sigma_{n,d}^2 = \Big[\big(\boldsymbol{\Sigma}_{d,\mathcal{U}\mathcal{U}} + \sigma_{n,d}^2\mathbf{I}\big)^{-1}\Big]_{mm}^{-1},
\label{eq:supp_condvar_all}
\end{equation}
where $\mathcal{U}$ holds all unmeasured objects including $m$. The greedy selection adds the candidate with the largest gain to the measured set and updates every covariance by the measurement of that object $m^\ast$,
\begin{equation}
\boldsymbol{\Sigma}_d \leftarrow \boldsymbol{\Sigma}_d - \frac{\boldsymbol{\Sigma}_{d, \cdot m^\ast}\, \boldsymbol{\Sigma}_{d, m^\ast \cdot}}{\Sigma_d(m^\ast, m^\ast) + \sigma_{n,d}^2},
\label{eq:supp_rank1}
\end{equation}
which is Eq.~\eqref{eq:gp_update} of the main paper for one new measurement. The measured values enter neither step, so the whole sequence of objects can be chosen before the first interaction.

\subsection{Loop Closure}
\label{sec:supp_loop}

\paragraph{Loop detection and correction.}
Loops are detected with a codebook of 64 DINOv3 feature clusters, built once by spherical k-means from 6.3 million patch features of 27,210 ADE20K and COCO images, none of them from the evaluation scenes. Each tracking keyframe is described by the normalized histogram of the nearest codewords of its patches, and earlier keyframes with a histogram similarity above 0.7 and a camera center within 1\,m are candidates. A candidate is verified by registering the depth points of the new keyframe to its Gaussians with a coarse and then a fine generalized ICP, and the loop is accepted when more than 90\% of the projected points agree in depth. Each accepted loop rebuilds a pose graph over all keyframes, and the correction of each keyframe moves the Gaussians anchored to it rigidly.

\paragraph{Coarse alignment by materials.}
With the physics map, the coarse generalized ICP of the verification is replaced by an alignment of material distributions. Each Gaussian keeps the running mean of the material distributions $\mathbf{p}$ of its patches over the keyframes in which it passes the visibility test of Sec.~\ref{sec:supp_physmap}. Up to 8,000 observed Gaussians of the candidate submap that project into the new keyframe are sampled, and the 6-DoF pose of the keyframe is optimized with Adam to minimize the mean squared Hellinger distance $1 - \sum_{c} \sqrt{s_c\, g_c}$ between the distribution $\mathbf{s}$ sampled bilinearly from the $48\times48$ class map of the new keyframe at the projection of a Gaussian and the distribution $\mathbf{g}$ of that Gaussian. Two stages of 30 iterations run on the class map blurred by 2 and then 0.5 patches, and the result initializes the fine generalized ICP with the acceptance test unchanged. Candidates with fewer than 200 such Gaussians are skipped. The class maps come from the network $h$ that already runs on every keyframe, so the alignment adds no feature computation.

Table~\ref{tab:supp_loop} gives the trajectory error on ScanNet with and without this alignment. It lowers the error on five of the six scenes, most on scene0059, where more loops are accepted. On Replica almost no loop closes, and on TUM fr1\_desk and fr2\_xyz close no loop and fr3\_office closes one per run, so the alignment changes little there.

\begin{table}[t]
\centering
\small
\begin{tabular}{l cc}
\toprule
Scene & G-ICP coarse & Material coarse \\
\midrule
scene0000\_00 & 5.47 & \textbf{5.23} \\
scene0059\_00 & 10.80 & \textbf{7.80} \\
scene0106\_00 & 9.00 & \textbf{8.15} \\
scene0169\_00 & \textbf{7.23} & 7.46 \\
scene0181\_00 & 13.59 & \textbf{13.00} \\
scene0207\_00 & 6.23 & \textbf{6.06} \\
\midrule
Mean & 8.72 & \textbf{7.95} \\
\bottomrule
\end{tabular}
\caption{ATE RMSE in cm on ScanNet with the coarse loop alignment by generalized ICP or by the material distributions, mean of three runs.}
\label{tab:supp_loop}
\end{table}

\FloatBarrier
\section{Data and Protocols}
\label{sec:supp_data}

\begin{table*}[t]
\centering
\small
\begin{tabular}{l ccc cc cc cc}
\toprule
 & \multicolumn{3}{c}{Default (source)} & \multicolumn{2}{c}{MatWeb} & \multicolumn{2}{c}{Cambridge} & \multicolumn{2}{c}{Eng. ToolBox} \\
\cmidrule(lr){2-4} \cmidrule(lr){5-6} \cmidrule(lr){7-8} \cmidrule(lr){9-10}
Class & $\rho$ & $E$ & $\nu$ & $\rho$ & $E$ & $\rho$ & $E$ & $\rho$ & $E$ \\
\midrule
aluminum & 2520 (M) & $7.8\mathrm{e}10$ (M) & 0.33 (M) & 2520 & $7.8\mathrm{e}10$ & 2700 & $7.5\mathrm{e}10$ & 2712 & $6.9\mathrm{e}10$ \\
steel & 7790 (M) & $2.0\mathrm{e}11$ (M) & 0.29 (M) & 7790 & $2.0\mathrm{e}11$ & 7850 & $2.0\mathrm{e}11$ & 7200 & $1.9\mathrm{e}11$ \\
bronze and brass & 8510 (M) & $1.1\mathrm{e}11$ (M) & 0.33 (M) & 8510 & $1.1\mathrm{e}11$ & 8935 & $1.3\mathrm{e}11$ & 8790 & $1.1\mathrm{e}11$ \\
plastic & 1130 (M) & $2.8\mathrm{e}9$ (M) & 0.34 (T) & 1130 & $2.8\mathrm{e}9$ & 1152 & $2.8\mathrm{e}9$ & 1195 & $2.8\mathrm{e}9$ \\
wood & 700 (C) & $1.1\mathrm{e}10$ (C) & 0.35 (W) & -- & -- & 700 & $1.1\mathrm{e}10$ & 675 & $9.9\mathrm{e}9$ \\
cardboard and paper & 812 (T) & -- & -- & -- & -- & -- & -- & 812 & -- \\
glass & 2358 (C) & $6.6\mathrm{e}10$ (C) & 0.23 (T) & -- & -- & 2358 & $6.6\mathrm{e}10$ & 2405 & $6.7\mathrm{e}10$ \\
fabric & -- & -- & -- & -- & -- & -- & -- & -- & -- \\
leather & 930 (C) & $2.2\mathrm{e}8$ (C) & -- & -- & -- & 930 & $2.2\mathrm{e}8$ & 860 & -- \\
rubber & 1230 (M) & $1.7\mathrm{e}7$ (M) & 0.50 (M) & 1230 & $1.7\mathrm{e}7$ & 1035 & $2.1\mathrm{e}6$ & 1100 & $3.2\mathrm{e}7$ \\
ceramic & 2400 (T) & -- & -- & -- & -- & -- & -- & 2400 & -- \\
stone & 2750 (C) & $3.5\mathrm{e}10$ (C) & 0.25 (T) & -- & -- & 2750 & $3.5\mathrm{e}10$ & 2700 & $5.2\mathrm{e}10$ \\
concrete & 2400 (C) & $1.9\mathrm{e}10$ (C) & 0.15 (T) & -- & -- & 2400 & $1.9\mathrm{e}10$ & 1500 & $1.7\mathrm{e}10$ \\
organic & 440 (C) & $6.6\mathrm{e}8$ (C) & -- & -- & -- & 440 & $6.6\mathrm{e}8$ & 225 & -- \\
foam & 54 (C) & $1.7\mathrm{e}6$ (C) & 0.33 (G) & -- & -- & 54 & $1.7\mathrm{e}6$ & 30 & -- \\
\bottomrule
\end{tabular}
\caption{Reference values with $\rho$ in kg/m$^3$ and $E$ in Pa. The default takes each property from the first source listing it, marked M for MatWeb, C for Cambridge, T for Engineering ToolBox, W for Wood Handbook, and G for Gibson and Ashby. -- means no value.}
\label{tab:supp_ref_values}
\end{table*}

\subsection{Material Labels}
\label{sec:supp_labels}

Scene-level SLAM datasets have no material ground truth, so we label every mapped object with one of the 15 material classes of the network $h$.
Each object is labeled on a crop of the frame in which its ground-truth instance mask covers the most pixels, with the mask outlined, and the labels are verified by the authors on the same crops.
The following rules apply:
\begin{itemize}
\item The label is the dominant visible surface material, for example a fabric-covered sofa is fabric and laminate furniture is wood.
\item Cushions, pillows, mattresses, and comforters are labeled foam, since their stiffness and mass come from the filling rather than from the cover.
\item Display devices such as monitors, televisions, and tablets are labeled by their housing, which dominates their mass and stiffness, as the glass is only a thin layer on the frame.
\item An object is left unlabeled when its material cannot be judged from the images, when the mask covers a different object, or when two materials are mixed without a dominant one.
\end{itemize}
Of the mapped objects, 181 are labeled on Replica and 172 on ScanNet, and the other 94 and 32 are left out.

\subsection{Reference Values}
\label{sec:supp_refsrc}

No dataset provides the modulus and Poisson's ratio of the objects in indoor scenes. Both are measured by loading cut samples of a material in a testing machine, and an object such as a sofa combines a frame, foam, and fabric, so it has no single modulus. We therefore take the reference values for Replica and ScanNet from material databases, which are measured on such samples, and test the density against weighed objects on ABO-500 and our captures.

Each material class receives one reference density, modulus, and Poisson's ratio from public material databases, the same from which VoMP~\cite{dagli2025vomp} builds its training materials. A class takes each property from the first of MatWeb~\cite{matweb}, the Cambridge Materials Data Book~\cite{cambridge2011materials}, and the Engineering ToolBox~\cite{engtoolbox} that lists it, as the median over the typical indoor materials of the class. Wood moduli are taken along the grain in every source. The three sources list no Poisson's ratio for wood and foam, which we take from the Wood Handbook~\cite{ross2010wood} and Gibson and Ashby~\cite{ashby1997cellular}. A class without a value for a property is not scored for that property, and fabric has no value in any source. Table~\ref{tab:supp_ref_values} lists the values and their sources.

To test this choice of sources, Table~\ref{tab:supp_refsrc} repeats the scores of Table~\ref{tab:main_physics} of the main paper under each source alone. Our density is the most accurate under every source on both datasets, and so is our modulus except under MatWeb alone on Replica, where VoMP is more accurate on the 38 objects with a reference value. For Poisson's ratio VoMP gives the lowest error in most rows, as with the default reference. Under this reference all but one of the 202 objects scored for $\nu$ have a value between 0.29 and 0.35, and a constant of 0.34 would give a lower error than any method, so $\nu$ separates the methods little on these scenes. VoMP predicts a nearly constant value, with a standard deviation of 0.021 on Replica and 0.013 on ScanNet against 0.031 and 0.025 for ours, which matches this narrow band.

\begin{table*}[t]
\centering
\small
\begin{tabular}{l c cccc c cccc}
\toprule
 & \multicolumn{5}{c}{Replica} & \multicolumn{5}{c}{ScanNet} \\
\cmidrule(lr){2-6} \cmidrule(lr){7-11}
Reference & $n$ & NeRF2Physics & PIXIE & VoMP & Ours & $n$ & NeRF2Physics & PIXIE & VoMP & Ours \\
\midrule
\multicolumn{11}{l}{\textit{ALDE $\rho$ $\downarrow$}} \\
Default & 127 & 0.723 & 0.977 & 0.902 & \textbf{0.360} & 123 & 0.633 & 0.804 & 0.733 & \textbf{0.290} \\
MatWeb only & 38 & 0.522 & 0.888 & 0.377 & \textbf{0.253} & 53 & 0.659 & 1.134 & 1.257 & \textbf{0.351} \\
Cambridge only & 105 & 0.842 & 0.997 & 0.996 & \textbf{0.411} & 114 & 0.663 & 0.796 & 0.714 & \textbf{0.300} \\
Eng. ToolBox only & 127 & 0.875 & 1.077 & 1.083 & \textbf{0.508} & 123 & 0.624 & 0.801 & 0.737 & \textbf{0.299} \\
\midrule
\multicolumn{11}{l}{\textit{ALDE $E$ $\downarrow$}} \\
Default & 105 & 2.781 & 6.928 & 2.564 & \textbf{1.359} & 114 & 2.521 & 10.158 & 1.329 & \textbf{1.063} \\
MatWeb only & 38 & 2.918 & 8.285 & \textbf{0.524} & 0.932 & 53 & 3.138 & 9.513 & 1.245 & \textbf{0.892} \\
Cambridge only & 105 & 2.782 & 6.934 & 2.565 & \textbf{1.356} & 114 & 2.527 & 10.164 & 1.328 & \textbf{1.064} \\
Eng. ToolBox only & 62 & 2.504 & 8.873 & 0.905 & \textbf{0.753} & 111 & 2.516 & 10.188 & 1.192 & \textbf{1.003} \\
\midrule
\multicolumn{11}{l}{\textit{MAE $\nu$ $\downarrow$}} \\
Default & 90 & 0.040 & 0.038 & \textbf{0.019} & 0.022 & 112 & 0.041 & 0.031 & \textbf{0.017} & \textbf{0.017} \\
MatWeb only & 2 & 0.026 & 0.031 & \textbf{0.013} & 0.047 & 15 & \textbf{0.011} & 0.017 & 0.041 & 0.024 \\
Cambridge only & 0 & -- & -- & -- & -- & 0 & -- & -- & -- & -- \\
Eng. ToolBox only & 39 & 0.040 & 0.042 & \textbf{0.018} & 0.024 & 53 & 0.032 & 0.027 & \textbf{0.020} & 0.026 \\
\bottomrule
\end{tabular}
\caption{Scores of Table~\ref{tab:main_physics} of the main paper under the default reference and under each source alone. $n$ is the number of objects whose class has a value in that reference. Bold marks the best per row and dataset. The Cambridge Materials Data Book lists no Poisson's ratio, marked --.}
\label{tab:supp_refsrc}
\end{table*}

\subsection{ABO-500 Protocol}
\label{sec:supp_abo}

ABO-500~\cite{zhai2024physical} provides for each product 30 posed views at $1024\times1024$ with object masks, a NeRF reconstruction with rendered depth, and the catalog weight. It is split into 300 training, 100 validation, and 100 test objects. All methods share the geometry, the volume, and the integration of the mass, and differ only in the predicted density.

Our method runs on a grid of $64^3$ cells over the bounding cube of the NeRF points. The cells that contain points are occupied and take the place of the Gaussians of an object in Sec.~\ref{sec:method_fusion} of the main paper. Each view is encoded by DINOv3 at $768\times768$ as a keyframe, and a cell receives the mean patch feature over the views in which it is seen, where its depth agrees with the NeRF depth within 2\,cm. The network $h$, the category prior, and the fusion are applied as in the main paper with the same temperature and calibration, without the support term since each product stands alone.

The volume is carved from the masks and the NeRF depth of all 30 views on a $128^3$ grid, as in the carving model of NeRF2Physics. This model needs only a density. Its thickness model also needs a thickness for each material, which NeRF2Physics asks from a language model and which the other sources could obtain only by the same query. The mass is the sum over the carved cells of the density of the nearest seen cell times the cell volume and the factor 0.6 of NeRF2Physics for hollow and concave parts. For the fitted variant, the mass with the factor 0.6 is multiplied for each source by $\exp\big(\operatorname{median}\log(m / \hat{m})\big)$ of the catalog mass $m$ and the predicted mass $\hat{m}$ over the validation objects, and Table~\ref{tab:supp_abo_full} lists this multiplier after each source. PIXIE lifts CLIP features of the 30 views into the same cells and predicts their densities with its released networks. VoMP takes the 30 views as its renderings and predicts the densities at the occupied cells. NeRF2Physics asks GPT-3.5 Turbo, as in its code, for candidate materials with their densities from the caption released with ABO-500 and assigns them to the NeRF points by CLIP similarity. This is a new query and not the material proposals released with the benchmark.

The rows reported with their own volume models in Table~\ref{tab:supp_abo_full} are taken from Table~1 of NeRF2Physics~\cite{zhai2024physical} for Image2mass and NeRF2Physics and from Table~1 of PhysGS~\cite{chopra2025physgs}. We also re-run the released code of NeRF2Physics with its thickness and carving volume models and the material proposals released with the benchmark, and evaluate its predicted mass range at the middle. Our shared protocol uses a new query for the proposals and its own carving grid, so its carving row differs from that of the re-run. The re-run with the thickness model reproduces the reported errors on the test split, with an ALDE of 0.779 against 0.771. For the carved volume, NeRF2Physics reports an ALDE of 0.749 on the validation split, while the released code gives 1.677 with its default factor 0.6 and 0.885 with a refitted factor, so that ablation appears to use settings other than the released defaults. With its own thickness model NeRF2Physics reaches a lower mass error than any source under the shared volume, as the thickness proposed by the language model accounts for hollow objects, while the shared protocol compares the densities alone.

\subsection{Real-World Captures}
\label{sec:supp_real}
\begin{figure}[t]
  \centering
  \includegraphics[width=\linewidth]{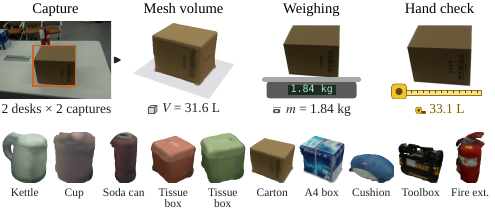}
  \caption{Ground truth of the real captures. Top, the carton of one capture with its mesh volume $V$, its weighed mass $m$, and the volume measured by hand as a check. Bottom, the meshes of the evaluated objects.}
  \label{fig:supp_real_gt}
\end{figure}
\paragraph{Captures and camera poses.}
We capture two desks with a handheld Intel RealSense L515. A black desk carries seven weighed objects and a white desk six, with the fire extinguisher on both, and each desk is captured twice at $960\times540$ with a partly different set of these objects. The room of Fig.~\ref{fig:teaser} of the main paper is captured once at $1280\times720$ and carries no weighed object. All captures are recorded at 30\,Hz and tracked online by an RGB-D visual odometry that follows direct sparse odometry with the measured depth and selects the keyframes. Its poses serve as the reference trajectory. The desk captures give 129 to 378 keyframes out of 2,039 to 3,584 frames, and our system maps these keyframes with their reference poses. The room capture keeps all 9,229 frames, and our full system tracks and maps every tenth frame on its own.
\paragraph{Measured mass and volume.}
Each object is weighed on a scale. For the volume, the keyframes of each capture are fused with their reference poses into a TSDF mesh~\cite{curless1996volumetric} with 4\,mm voxels and a 4\,cm truncation. The table plane is fitted by RANSAC, each object is cut out above it, its open bottom is closed on the plane, and the volume enclosed by the mesh is taken. An object seen in several captures takes the median over them, and all methods share this volume to turn their predicted densities into masses. Fig.~\ref{fig:supp_real_gt} shows these steps for the carton. For the A4 paper box, the carton, the tissue boxes, and the soda can, we also measure the dimensions by hand to check the mesh volume. The mesh volume differs from the volume of these dimensions by $-4.5$ to $+1.2\%$ on the two large boxes and by $+2$ to $+32\%$ on the small objects, since the fused surface widens a small object by about 1\,cm on each side. With these hand-measured volumes, or with any of 15 mesh settings with voxels of 3 to 5\,mm and truncations of 1.5 to 5\,cm on each desk, our ALDE stays the lowest under both factors in all 225 combinations.

\paragraph{Objects and matching to the map.}
Each capture is mapped with SAM~2 masks, and the mapped objects are matched to the weighed objects on renderings of the object labels. An object split into several mapped objects takes the log mean of their predictions weighted by their numbers of Gaussians. The monitor is left out, since its thin screen gives no closed volume at the common mesh setting, and so are the wet wipes, which match no mapped object. This leaves ten objects in 19 object-capture pairs. Four of their names, fire extinguisher, kettle, soda can, and toolbox, are not in the vocabulary of 82 names.

\subsection{Compared Methods}
\label{sec:supp_baselines}

The appearance-based methods run on the objects of our maps. NeRF2Physics~\cite{zhai2024physical} is given the annotated class name of each object as its caption and GPT-4o mini as its language model on the scenes, with Young's modulus added to its density prompt, and its Poisson's ratio is fixed at 0.3. PIXIE~\cite{le2025pixie} and VoMP~\cite{dagli2025vomp} run their released networks, VoMP on 150 renderings of each object mesh.

The Robot Experimenter~\cite{haughton2022real} releases no code, so we reimplement its regression head and its selection on our object features, with the disagreement of an ensemble of five heads in place of its softmax entropy, which is not defined for continuous values. The interpolation and graph methods~\cite{cover1967nearest,watson1964smooth,zhu2003semi} propagate the errors of our fused estimates, and PUGS~\cite{shuai2025pugs} and the core-set selection~\cite{sener2017active} run on our object features. The compared propagation methods are tuned on the two datasets on which they are not evaluated, while our kernel keeps the settings of Sec.~\ref{sec:supp_gp} on every dataset, and scenes with fewer than four objects are skipped for selection.

\section{Additional Results}
\label{sec:supp_results}

\subsection{Predicted Uncertainty under Degradation}
\label{sec:supp_sigma_degrade}
\begin{table}[t]
\centering
\small
\resizebox{\linewidth}{!}{%
\begin{tabular}{l ccc ccc}
\toprule
 & \multicolumn{3}{c}{Predicted $\sigma$} & \multicolumn{3}{c}{$|\Delta\mu|$ from clean} \\
\cmidrule(lr){2-4} \cmidrule(lr){5-7}
Input & $\log\rho$ & $\log E$ & $\nu$ & $\log\rho$ & $\log E$ & $\nu$ \\
\midrule
Clean & 0.149 & 0.416 & 0.026 & 0.000 & 0.000 & 0.000 \\
Blur 2\,px & 0.154 & 0.427 & 0.027 & 0.010 & 0.027 & 0.002 \\
Blur 4\,px & 0.161 & 0.442 & 0.028 & 0.018 & 0.049 & 0.003 \\
Blur 8\,px & 0.176 & 0.481 & 0.029 & 0.032 & 0.085 & 0.006 \\
Blur 16\,px & 0.198 & 0.551 & 0.032 & 0.050 & 0.135 & 0.009 \\
\midrule
Noise 15 & 0.161 & 0.446 & 0.027 & 0.021 & 0.056 & 0.004 \\
Noise 30 & 0.169 & 0.465 & 0.028 & 0.027 & 0.073 & 0.005 \\
\midrule
Brightness 0.5 & 0.148 & 0.415 & 0.026 & 0.005 & 0.013 & 0.001 \\
Brightness 0.25 & 0.148 & 0.417 & 0.026 & 0.010 & 0.030 & 0.002 \\
Brightness 0.1 & 0.152 & 0.430 & 0.026 & 0.018 & 0.054 & 0.004 \\
\bottomrule
\end{tabular}}
\caption{Predicted uncertainty under image degradation. Median over 499,545 patches with an instance label in 228 frames of the 14 scenes, at the material class predicted on the clean image.}
\label{tab:supp_sigma_degrade}
\end{table}
\begin{figure}[t]
  \centering
  \includegraphics[width=\linewidth]{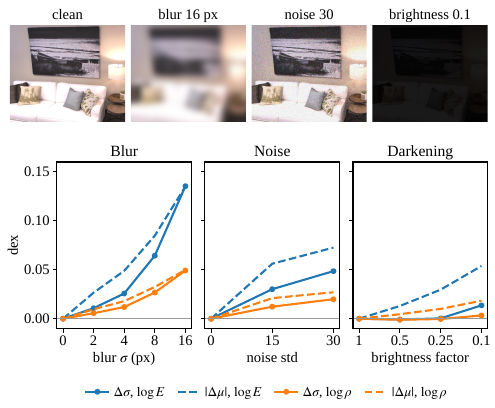}
  \caption{Predicted uncertainty under image degradation. Top, a crop of a Replica frame at the strongest levels. Bottom, the increase of the predicted standard deviation $\Delta\sigma$ and the change of the prediction $|\Delta\mu|$ in dex.}
  \label{fig:sigma_degrade}
\end{figure}

The fusion of Sec.~\ref{sec:method_fusion} of the main paper relies on the predicted standard deviation growing when the appearance is less informative. We degrade frames of the 14 scenes by Gaussian blur, additive Gaussian noise, and a global reduction of brightness and run the network $h$ on each version. For every patch with an instance label we record the predicted standard deviation and the change of the predicted value from the clean image. Fig.~\ref{fig:sigma_degrade} and Table~\ref{tab:supp_sigma_degrade} show that the predicted standard deviation grows with blur roughly as much as the prediction moves and with noise by about two thirds of it, while the change stays well within the predicted standard deviation. Darkening raises the standard deviation by less than 4\% and moves the prediction less than blur or noise at their strongest levels.

\subsection{Estimates During Mapping}
\label{sec:supp_online}

Table~\ref{tab:supp_online} shows that the online estimates of Sec.~\ref{sec:supp_physmap}, computed every 10 keyframes with the same fusion as the final map, stay within 0.05\,dex of the final map from a tenth of the keyframes on. The final map repeats the estimate with the object list and the support relations that the object process completes at the end of the sequence. In 9 of the 14 scenes the last online query equals the final map exactly, and in the others a few objects are added or removed or change their supporting object. The online errors of the main paper come from a repeated run and are scored on the objects that every source estimates, so their final values differ from the errors of Table~\ref{tab:main_physics} of the main paper.

\begin{table}[t]
\centering
\small
\begin{tabular}{l ccccc}
\toprule
Keyframes & 10\% & 25\% & 50\% & 75\% & 100\% \\
\midrule
Objects & 213 & 308 & 438 & 476 & 476 \\
$|\Delta \log_{10} E|$ & 0.049 & 0.036 & 0.022 & 0.009 & 0.000 \\
$|\Delta \log_{10} \rho|$ & 0.016 & 0.012 & 0.007 & 0.003 & 0.000 \\
\bottomrule
\end{tabular}
\caption{Median difference in dex between the online estimates and the final map over the 14 scenes, at the online query nearest to each share of the keyframes. Objects are those present in both.}
\label{tab:supp_online}
\end{table}

For the measurement during mapping in Sec.~\ref{sec:exp_ablation} of the main paper, up to three objects are chosen after 30 keyframes among the mapped objects that have a reference value, which serves as the measurement. In the final map, the other objects mapped by that time improve from 0.365 to 0.291 for the density and from 1.312 to 1.029 for the modulus, and those that enter the map later improve from 0.296 to 0.264 and from 1.070 to 1.012. The errors without the measurement, 0.337 and 1.215, differ slightly from the 0.342 and 1.265 of the online estimates in the main paper, since these runs repeat the mapping and are scored on the final map without the measured objects.

\subsection{Ground-Truth and SAM~2 Masks}
\label{sec:supp_masks}
\begin{figure*}[t]
  \centering
  \includegraphics[width=\linewidth]{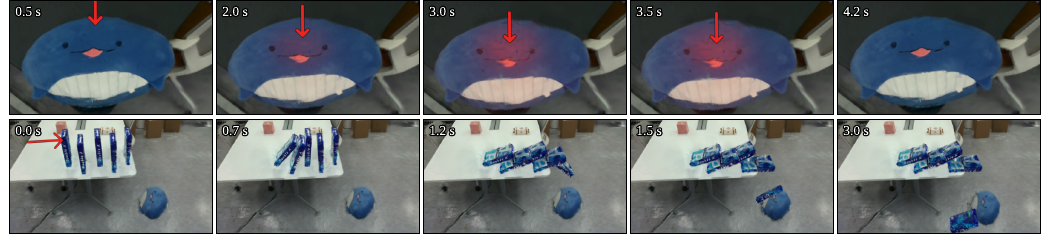}
  \caption{Further interactions in the real captures. Each frame gives the time after the start of its simulation. Top, the pillow of the room pressed down by 9.5\,cm and released, where red marks the deformation. Bottom, a chain of five paper reams in a separate capture.}
  \label{fig:supp_real_interactions}
\end{figure*}

The evaluation of the main paper maps each scene with the ground-truth instance masks, so that every labeled object is one object of the map. Here the 14 scenes are mapped again with the SAM~2 masks used on the real captures, and the same labeled objects are scored. The SAM~2 objects are assigned to the ground-truth objects by an automatic rule. The mesh of a SAM~2 object is projected into 30 evenly spaced keyframes of its own run, every vertex whose depth agrees with the dataset depth within 5\,cm votes for the ground-truth instance at its pixel, and the object goes to the instance with the most votes if that instance holds at least 30\% of them. As a check, the rule is applied to the runs with ground-truth masks, where the instance of every object is known, and it returns that instance for 274 of the 275 mapped objects of Replica and 190 of the 204 of ScanNet. When several SAM~2 objects are assigned to one ground-truth object, their densities and moduli are combined by a log mean weighted by their numbers of Gaussians, their Poisson's ratios by the weighted mean, and the material is that of the largest object. For simulation, a post-processing step after mapping can join such SAM~2 objects by the contact of their meshes and the similarity of their DINOv3 features.

Table~\ref{tab:supp_masks} compares the two masks on the labeled objects with assigned SAM~2 objects. With SAM~2 masks the density error grows by 0.03 on Replica and 0.04 on ScanNet, and the modulus error falls by 0.06 on Replica and grows by 0.13 on ScanNet, while the error of Poisson's ratio and the material accuracy barely change. The compared methods keep the ground-truth masks, and against them our map with SAM~2 masks still gives the lowest density error and the highest material accuracy on both datasets and the lowest modulus error on Replica. VoMP gives a modulus error lower by 0.014 only on ScanNet.

\begin{table}[t]
\centering
\small
\setlength{\tabcolsep}{3pt}
\resizebox{\linewidth}{!}{%
\begin{tabular}{l cccc cccc}
\toprule
 & \multicolumn{4}{c}{Replica, 130 objects} & \multicolumn{4}{c}{ScanNet, 127 objects} \\
\cmidrule(lr){2-5} \cmidrule(lr){6-9}
Method & Acc & $\rho$ & $E$ & $\nu$ & Acc & $\rho$ & $E$ & $\nu$ \\
\midrule
NeRF2Physics & 53.3 & 0.920 & 2.698 & 0.040 & 55.5 & 0.628 & 2.476 & 0.042 \\
PIXIE & -- & 1.095 & 6.407 & 0.036 & -- & 0.722 & 10.188 & 0.032 \\
VoMP & -- & 1.208 & 3.359 & \textbf{0.019} & -- & 0.666 & 1.292 & 0.017 \\
Ours & \textbf{80.8} & \textbf{0.433} & 1.488 & 0.021 & \textbf{66.1} & \textbf{0.294} & \textbf{1.175} & \textbf{0.014} \\
Ours, SAM~2 & 79.2 & 0.466 & \textbf{1.427} & 0.022 & 65.4 & 0.330 & 1.306 & 0.015 \\
\bottomrule
\end{tabular}}
\caption{Ground-truth and SAM~2 masks on the labeled objects with assigned SAM~2 objects. Material accuracy in \%, ALDE of $\rho$ and $E$, MAE of $\nu$. Only the last row uses SAM~2 masks.}
\label{tab:supp_masks}
\end{table}
\begin{table*}[t]
\centering
\small
\begin{tabular}{l c ccc cccc}
\toprule
 & & \multicolumn{3}{c}{Measured} & \multicolumn{4}{c}{Predicted density (kg/m$^3$)} \\
\cmidrule(lr){3-5} \cmidrule(lr){6-9}
Object & Captures & Mass (kg) & Volume (L) & Density (kg/m$^3$) & NeRF2Physics & PIXIE & VoMP & Ours \\
\midrule
Fire extinguisher & 4 & 5.00 & 4.71 & 1063 & 2983 & 321 & 726 & 1175 \\
Carton & 1 & 1.84 & 31.57 & 58 & 1457 & 287 & 953 & 679 \\
A4 paper box & 2 & 13.10 & 19.62 & 668 & 812 & 865 & 741 & 646 \\
Blue cushion & 2 & 0.348 & 14.18 & 25 & 298 & 398 & 1018 & 146 \\
Toolbox & 1 & 3.50 & 17.68 & 198 & 598 & 1443 & 854 & 861 \\
Kettle & 2 & 2.05 & 3.08 & 665 & 3032 & 618 & 690 & 3692 \\
Cup & 1 & 0.174 & 0.60 & 290 & 2519 & 320 & 596 & 2651 \\
Soda can & 2 & 0.52 & 0.64 & 812 & 2164 & 479 & 626 & 1099 \\
Tissue box, pink & 2 & 0.22 & 1.75 & 126 & 990 & 187 & 692 & 683 \\
Tissue box, green & 2 & 0.23 & 1.78 & 129 & 991 & 249 & 931 & 653 \\
\bottomrule
\end{tabular}
\caption{Objects of the real captures. The volume is the median mesh volume over the captures of an object and the density is the mass over this volume. Predictions are geometric means over the captures before the factor 0.6 or the fitted factor is applied.}
\label{tab:supp_real_objects}
\end{table*}

\subsection{Simulation}
\label{sec:supp_sim}

\paragraph{Replica and ScanNet scenes.}
The cushion and the toilet of Fig.~\ref{fig:sim_compare} of the main paper are simulated with Warp by an explicit tetrahedral FEM with a Neo-Hookean material on cubes of 3\,cm, with the Lam\'e parameters and node masses from the estimated $E$, $\nu$, and density. An object whose modulus lies above 90\,MPa has all its nodes fixed and keeps its shape and position, since leather and stiffer materials would strain by less than 0.1\% under these forces. The force acts on the nodes around a load point, rises linearly from zero at 1\,s, and is released on the cushion at 5\,s. With the parameters of PIXIE the toilet collapses under its own weight before the force starts, and the force then pushes it to the left. The sofa under the cushion is a rigid body with our parameters for every source, and the cushion nodes nearest the sofa move with it. The floor is a plane, the rest of the scene is only rendered, and the Gaussians of the object follow the deformation of its tetrahedra.

\paragraph{Real captures.}
The interactions of Fig.~\ref{fig:teaser} of the main paper use the room capture and treat the air purifier, the paper box, and the chair as rigid bodies, since their estimated moduli lie above 90\,MPa. Each has a collision mesh from the convex hull of its Gaussians with a flat bottom and a mass from its estimated density. A push is a change of velocity of 2.6, 1.5, and 1.6\,m/s, applied from 0.5\,s for 0.2\,s as the force that produces it at a point on the back of the object.

Fig.~\ref{fig:supp_real_interactions} shows two further interactions. The pillow of the room has an estimated modulus of $2.1\times10^{5}$\,Pa and is simulated as a deformable body with the FEM above on cubes of 2.5\,cm. A sphere with a radius of 10\,cm presses it from above with a force that rises from 1\,s and is released at 4\,s. The pillow is 25\,cm high, is dented by 9.5\,cm, and returns to its rest shape. The chain of paper reams uses a separate capture of 3,130 frames, which our full system tracks and maps on its own. Five reams stand in a row on a table, and each is a rigid box fitted to its Gaussians with a mass of 1.8 to 2.4\,kg from the estimated densities. The pillow on the floor next to the table is an elastic body with the parameters estimated in this capture. The first ream is pushed with 6\,N for 0.25\,s, the five reams fall in turn, and the last one drops from the table onto the pillow, bounces off it, and falls to the floor. The chain also completes for pushes of 3 to 10\,N, while the path of the last ream after the table varies.

\subsection{Real-World Results}
\label{sec:supp_real_results}

\paragraph{Per-object results.}
Table~\ref{tab:supp_real_objects} lists the measured values of each object and the densities that each method predicts. Our predictions are close to the effective density of the filled paper box and fire extinguisher and are the closest of all methods for the cushion. They exceed it by a factor of 5 to 12 for hollow objects such as the cup, the carton, and the tissue boxes, whose material is much denser than the object as a whole. PIXIE predicts low densities for most objects, which suits the hollow objects but not the filled ones. The APE of the mass on the real captures is 2.89, 1.57, 3.97, and 1.77 for NeRF2Physics, PIXIE, VoMP, and ours with the factor 0.6, and 0.58, 1.15, 1.12, and 0.74 with the fitted factor.

\begin{table}[t]
\centering
\small
\begin{tabular}{l cc}
\toprule
 & $K{=}1$ & $K{=}2$ \\
\midrule
\multicolumn{3}{l}{\textit{Propagation of random measurements}} \\
Before measurement & 0.911 & 0.911 \\
Kernel regression~\cite{watson1964smooth} & 1.186 & 1.101 \\
Nearest neighbors~\cite{cover1967nearest} & 1.177 & 1.105 \\
Harmonic propagation~\cite{zhu2003semi} & 0.934 & 0.945 \\
Robot Experimenter~\cite{haughton2022real} & 1.683 & 1.409 \\
PUGS~\cite{shuai2025pugs} & 1.683 & 1.414 \\
Ours & \textbf{0.922} & \textbf{0.924} \\
\midrule
\multicolumn{3}{l}{\textit{Selection, with our propagation}} \\
Random & 0.922 & \textbf{0.924} \\
Uncertainty sampling & 1.016 & 0.962 \\
Core-set~\cite{sener2017active} & 0.947 & 1.062 \\
Variance reduction & 1.051 & 1.004 \\
Robot Experimenter~\cite{haughton2022real} & 0.924 & 0.926 \\
Ours & \textbf{0.822} & 0.928 \\
\bottomrule
\end{tabular}
\caption{Measurement propagation and selection on the real captures. ALDE of the mass on the weighed objects that are not measured, with the factor 0.6.}
\label{tab:supp_real_prop}
\end{table}

\paragraph{Measurement propagation and selection.}
Each capture has four to six weighed objects, so we measure one or two of them and evaluate the others of the same capture. The measured value of an object is its mass divided by 0.6 times its volume as on ABO-500, and the errors are averaged over the captures. The error before measurement is 0.911 as the mean over the captures and 0.910 in Table~\ref{tab:main_physics} of the main paper as the mean over the 19 object-capture pairs. For propagation every choice of the measured objects is averaged, and for selection each rule makes its own choice. The compared methods use the settings chosen for ScanNet. Table~\ref{tab:supp_real_prop} shows that our propagation is more accurate than the compared methods, but it does not change the error before measurement by more than 0.02 on average. A measurement corrects objects that are filled or hollow in the same way, as measuring one tissue box lowers the error of the other from 1.19 to 0.25, but misleads look-alike objects that differ inside, as measuring the empty carton raises the error of the filled paper box from 0.56 to 2.02. With one measurement our selection lowers the error from 0.911 to 0.822, and with two measurements it is within 0.004 of a random choice and of the Robot Experimenter.

\subsection{Full Tables}
\label{sec:supp_full}

Table~\ref{tab:supp_abo_full} extends the ABO-500 columns of Table~\ref{tab:main_physics} of the main paper with APE and with the reported and re-run rows described in Sec.~\ref{sec:supp_abo}, and Table~\ref{tab:supp_main_full} extends its Replica and ScanNet columns with the material accuracy and MnRE. Tables~\ref{tab:supp_prop_full} and~\ref{tab:supp_sel_full} give all compared propagations and selections with the MAE of $\nu$. In Table~\ref{tab:supp_prop_full}, Class-wise mean adds to each unmeasured object the mean correction of the measured objects of its material, and Ours w/o material term keeps only the feature term of our kernel.

\makeatletter\setlength{\@fptop}{0pt}\setlength{\@dblfptop}{0pt}\setlength{\@fpsep}{14pt}\setlength{\@dblfpsep}{14pt}\makeatother

\begin{table}[t]
\centering
\footnotesize
\setlength{\tabcolsep}{2pt}
\begin{tabular*}{\linewidth}{@{\extracolsep{\fill}} l l cccc}
\toprule
Method & Volume & ADE $\downarrow$ & ALDE $\downarrow$ & APE $\downarrow$ & MnRE $\uparrow$ \\
\midrule
\multicolumn{6}{l}{\textit{Reported, own volume model}} \\
Image2mass~\cite{standley2017image2mass} & own & 12.496 & 1.792 & 0.976 & 0.341 \\
NeRF2Physics~\cite{zhai2024physical} & own & 8.730 & 0.771 & 1.061 & 0.552 \\
PhysGS~\cite{chopra2025physgs} & own & 8.254 & 0.999 & 0.819 & 0.474 \\
\midrule
\multicolumn{6}{l}{\textit{NeRF2Physics, released code re-run by us}} \\
NeRF2Physics & thickness & 9.871 & 0.779 & 1.148 & 0.551 \\
NeRF2Physics & carving & 351.689 & 1.901 & 20.337 & 0.258 \\
\midrule
\multicolumn{6}{l}{\textit{Shared protocol: carving volume, factor 0.6}} \\
NeRF2Physics & carving & 424.848 & 1.958 & 23.749 & 0.252 \\
PIXIE & carving & 177.957 & 1.505 & 11.225 & 0.368 \\
VoMP & carving & 429.114 & 1.884 & 27.160 & 0.283 \\
Ours & carving & \textbf{71.308} & \textbf{1.248} & \textbf{5.261} & \textbf{0.392} \\
\midrule
\multicolumn{6}{l}{\textit{Shared protocol, 0.6 times a multiplier fitted on val}} \\
NeRF2Physics ($\times$0.20) & carving & 76.364 & 1.168 & 4.475 & 0.438 \\
PIXIE ($\times$0.61) & carving & 105.777 & 1.482 & 6.836 & 0.379 \\
VoMP ($\times$0.22) & carving & 87.615 & 1.241 & 5.800 & 0.424 \\
Ours ($\times$0.46) & carving & \textbf{27.953} & \textbf{0.991} & \textbf{2.279} & \textbf{0.481} \\
\bottomrule
\end{tabular*}
\caption{ABO-500 columns of Table~\ref{tab:main_physics} of the main paper with APE, the rows reported with their own volume models, and the released code of NeRF2Physics re-run by us. ADE in kg. Bold marks the best in each shared-protocol block.}
\label{tab:supp_abo_full}
\end{table}

\begin{table*}[t]
\centering
\footnotesize
\setlength{\tabcolsep}{2.5pt}
\begin{tabular*}{\linewidth}{@{\extracolsep{\fill}} l c cc cc c c cc cc c c}
\toprule
 & \multicolumn{6}{c}{Replica, 8 scenes} & \multicolumn{6}{c}{ScanNet, 6 scenes} & Time / scene \\
\cmidrule(lr){2-7} \cmidrule(lr){8-13}
 & & \multicolumn{2}{c}{$\rho$} & \multicolumn{2}{c}{$E$} & $\nu$ & & \multicolumn{2}{c}{$\rho$} & \multicolumn{2}{c}{$E$} & $\nu$ & \\
\cmidrule(lr){3-4} \cmidrule(lr){5-6} \cmidrule(lr){9-10} \cmidrule(lr){11-12}
Method & Acc$\uparrow$ & ALDE$\downarrow$ & MnRE$\uparrow$ & ALDE$\downarrow$ & MnRE$\uparrow$ & MAE$\downarrow$ & Acc$\uparrow$ & ALDE$\downarrow$ & MnRE$\uparrow$ & ALDE$\downarrow$ & MnRE$\uparrow$ & MAE$\downarrow$ & Replica / ScanNet \\
\midrule
NeRF2Physics~\cite{zhai2024physical} & 51.8 & 0.723 & 0.568 & 2.781 & 0.131 & 0.040 & 48.7 & 0.633 & 0.567 & 2.521 & 0.208 & 0.041 & 48\,s / 61\,s \\
PIXIE~\cite{le2025pixie} & -- & 0.977 & 0.433 & 6.928 & 0.051 & 0.038 & -- & 0.804 & 0.534 & 10.158 & 0.001 & 0.031 & 26\,s / 26\,s \\
VoMP~\cite{dagli2025vomp} & -- & 0.902 & 0.566 & 2.564 & 0.348 & \textbf{0.019} & -- & 0.733 & 0.591 & 1.329 & 0.459 & \textbf{0.017} & 70\,min / 69\,min \\
Ours & \textbf{77.9} & \textbf{0.360} & \textbf{0.746} & \textbf{1.359} & \textbf{0.416} & 0.022 & \textbf{66.9} & \textbf{0.290} & \textbf{0.802} & \textbf{1.063} & \textbf{0.551} & \textbf{0.017} & \textbf{0.8\,s / 1.5\,s} \\
\bottomrule
\end{tabular*}
\caption{Replica and ScanNet columns of Table~\ref{tab:main_physics} of the main paper with the material accuracy and MnRE. Same objects and protocol. PIXIE and VoMP predict no material class, so they have no material accuracy.}
\label{tab:supp_main_full}
\end{table*}

\begin{table*}[t]
\centering
\footnotesize
\setlength{\tabcolsep}{2.5pt}
\begin{tabular*}{\linewidth}{@{\extracolsep{\fill}} l ccc ccc ccc ccc cc c}
\toprule
 & \multicolumn{6}{c}{Replica} & \multicolumn{6}{c}{ScanNet} & \multicolumn{2}{c}{ABO-500} & Time (ms) \\
\cmidrule(lr){2-7} \cmidrule(lr){8-13} \cmidrule(lr){14-15}
 & \multicolumn{3}{c}{$K{=}3$} & \multicolumn{3}{c}{$K{=}10$} & \multicolumn{3}{c}{$K{=}3$} & \multicolumn{3}{c}{$K{=}10$} & $K{=}10$ & $K{=}50$ & scene / ABO \\
\cmidrule(lr){2-4} \cmidrule(lr){5-7} \cmidrule(lr){8-10} \cmidrule(lr){11-13}
Method & $\rho$ & $E$ & $\nu$ & $\rho$ & $E$ & $\nu$ & $\rho$ & $E$ & $\nu$ & $\rho$ & $E$ & $\nu$ & mass & mass & \\
\midrule
Before measurement & 0.357 & 1.348 & 0.0229 & 0.357 & 1.348 & 0.0229 & 0.290 & 1.052 & 0.0170 & 0.290 & 1.052 & 0.0170 & 1.248 & 1.248 & -- \\
\midrule
Kernel regression~\cite{watson1964smooth} & 0.389 & 1.356 & 0.0241 & 0.298 & 1.089 & 0.0208 & 0.370 & 1.231 & 0.0188 & 0.301 & 1.016 & 0.0130 & \textbf{0.971} & 0.864 & 0.02 / 0.20 \\
Nearest neighbors~\cite{cover1967nearest} & 0.427 & 1.495 & 0.0252 & 0.362 & 1.290 & 0.0227 & 0.381 & 1.248 & 0.0217 & 0.340 & 1.163 & 0.0156 & 1.152 & 0.929 & 0.03 / 0.29 \\
Harmonic propagation~\cite{zhu2003semi} & 0.336 & 1.214 & 0.0216 & 0.280 & 1.069 & 0.0206 & 0.297 & 0.994 & 0.0164 & 0.289 & 0.963 & 0.0137 & 1.093 & 0.861 & 0.16 / 10 \\
Robot Experimenter~\cite{haughton2022real} & 0.747 & 2.203 & 0.0099 & 0.397 & 1.200 & 0.0055 & 0.542 & 1.037 & 0.0130 & 0.405 & 0.824 & 0.0090 & 1.037 & \textbf{0.764} & 105 / 108 \\
PUGS~\cite{shuai2025pugs} & 0.638 & 1.947 & \textbf{0.0095} & 0.292 & \textbf{0.843} & \textbf{0.0049} & 0.515 & 0.973 & \textbf{0.0117} & 0.327 & 0.673 & \textbf{0.0069} & 1.132 & 0.807 & 0.02 / 0.22 \\
Class-wise mean & 0.315 & \textbf{1.094} & 0.0174 & 0.270 & 0.901 & 0.0135 & 0.269 & 0.825 & 0.0150 & 0.244 & 0.617 & 0.0127 & 1.213 & 1.033 & 0.02 / 0.10 \\
Ours w/o material term & 0.323 & 1.179 & 0.0215 & 0.274 & 1.029 & 0.0198 & 0.277 & 0.940 & 0.0164 & 0.275 & 0.921 & 0.0136 & 1.052 & 0.881 & 0.03 / 0.87 \\
Ours & \textbf{0.305} & 1.106 & 0.0194 & \textbf{0.251} & 0.886 & 0.0157 & \textbf{0.258} & \textbf{0.802} & 0.0150 & \textbf{0.225} & \textbf{0.616} & 0.0118 & 1.099 & 0.860 & 0.03 / 0.87 \\
\bottomrule
\end{tabular*}
\caption{Full version of Table~\ref{tab:prop_compare} of the main paper with all compared propagations and the MAE of $\nu$. Same protocol.}
\label{tab:supp_prop_full}
\end{table*}

\begin{table*}[t]
\centering
\footnotesize
\setlength{\tabcolsep}{2.5pt}
\begin{tabular*}{\linewidth}{@{\extracolsep{\fill}} l ccc ccc ccc ccc cc c}
\toprule
 & \multicolumn{6}{c}{Replica} & \multicolumn{6}{c}{ScanNet} & \multicolumn{2}{c}{ABO-500} & Time (ms) \\
\cmidrule(lr){2-7} \cmidrule(lr){8-13} \cmidrule(lr){14-15}
 & \multicolumn{3}{c}{$K{=}3$} & \multicolumn{3}{c}{$K{=}10$} & \multicolumn{3}{c}{$K{=}3$} & \multicolumn{3}{c}{$K{=}10$} & $K{=}10$ & $K{=}50$ & scene / ABO \\
\cmidrule(lr){2-4} \cmidrule(lr){5-7} \cmidrule(lr){8-10} \cmidrule(lr){11-13}
Method & $\rho$ & $E$ & $\nu$ & $\rho$ & $E$ & $\nu$ & $\rho$ & $E$ & $\nu$ & $\rho$ & $E$ & $\nu$ & mass & mass & \\
\midrule
Random & 0.305 & 1.106 & 0.0194 & 0.251 & 0.886 & 0.0157 & 0.258 & 0.802 & 0.0150 & 0.225 & 0.616 & 0.0118 & 1.099 & 0.860 & 0.00 / 0.00 \\
Uncertainty sampling & 0.355 & 1.317 & 0.0200 & 0.264 & 0.910 & 0.0159 & 0.243 & 0.761 & 0.0136 & 0.233 & 0.596 & 0.0117 & 1.194 & 0.996 & 0.27 / 78 \\
Core-set~\cite{sener2017active} & 0.292 & 1.056 & 0.0192 & 0.246 & 0.904 & 0.0157 & 0.268 & 0.883 & 0.0142 & 0.241 & 0.654 & 0.0115 & 1.173 & 0.949 & 0.25 / 56 \\
Variance reduction & 0.302 & 1.093 & 0.0179 & 0.243 & 0.850 & 0.0154 & 0.219 & \textbf{0.664} & 0.0130 & 0.227 & 0.583 & 0.0112 & \textbf{0.955} & 0.758 & 0.69 / 168 \\
Robot Experimenter~\cite{haughton2022real} & 0.311 & 1.122 & 0.0195 & 0.246 & 0.869 & 0.0157 & 0.271 & 0.883 & 0.0147 & 0.232 & 0.629 & 0.0118 & 1.132 & 0.943 & 2\,659 / 32\,846 \\
Ours & \textbf{0.259} & \textbf{0.929} & \textbf{0.0173} & \textbf{0.234} & \textbf{0.821} & \textbf{0.0152} & \textbf{0.212} & 0.679 & \textbf{0.0124} & \textbf{0.220} & \textbf{0.571} & \textbf{0.0107} & 0.974 & \textbf{0.688} & 2.1 / 1\,010 \\
\bottomrule
\end{tabular*}
\caption{Full version of Table~\ref{tab:sel_compare} of the main paper with the MAE of $\nu$. Same protocol.}
\label{tab:supp_sel_full}
\end{table*}